\documentclass[10pt,twocolumn,letterpaper]{article}

\ifdefined\WorldBindReview
  \usepackage[review]{cvpr}
  \def\confName{CVPR}
  \def\confYear{2027}
\else
  \usepackage[pagenumbers]{cvpr}
\fi

\newcommand{\figcapcompact}{\par\vspace{-6pt}}  %
\newcommand{\figendcompact}{\vspace{-8pt}}  %
\newcommand{\tabcapcompact}{\vspace{-4pt}}  %
\newcommand{\tabendcompact}{\vspace{-8pt}}  %
\newcommand{\paracompact}{\vspace{-5pt}}  %
\usepackage{tikz}
\definecolor{hRedDark}{HTML}{8A1219}\definecolor{hRedLight}{HTML}{FE6260}
\definecolor{hYellowDark}{HTML}{8A6E10}\definecolor{hYellowLight}{HTML}{F6DD75}
\definecolor{hBlueDark}{HTML}{0D5F92}\definecolor{hBlueLight}{HTML}{6ABAFD}
\definecolor{hGreenDark}{HTML}{008101}\definecolor{hGreenLight}{HTML}{64E470}
\definecolor{hRing}{HTML}{6E9C9A}\definecolor{hCenter}{HTML}{A9BCC9}
\DeclareRobustCommand{\handleicon}[2]{\tikz[baseline=-0.55ex]{%
    \fill[hRing] (0,0) ellipse (0.62em and 0.48em);%
    \fill[hCenter] (0,0) ellipse (0.3em and 0.22em);%
    \draw[#1,line width=0.8pt] (0,0) ellipse (0.62em and 0.48em);%
    \draw[#2,line width=0.6pt] (0,0) ellipse (0.38em and 0.29em);}}
\newcommand{\hRed}{\handleicon{hRedDark}{hRedLight}}
\newcommand{\hYellow}{\handleicon{hYellowDark}{hYellowLight}}
\newcommand{\hBlue}{\handleicon{hBlueDark}{hBlueLight}}
\newcommand{\hGreen}{\handleicon{hGreenDark}{hGreenLight}}
\definecolor{figCamRed}{HTML}{E23434}
\definecolor{figCamBlue}{HTML}{2470E6}\definecolor{figRouteOrange}{HTML}{F08018}
\definecolor{figCropOrange}{HTML}{E77817}
\definecolor{trajYellow}{HTML}{D9A600}\definecolor{trajRed}{HTML}{E5413F}\definecolor{trajMagenta}{HTML}{D23CD0}
\definecolor{trajBlue}{HTML}{2A8DDB}\definecolor{trajGreen}{HTML}{23A834}
\definecolor{videoNote}{HTML}{8584FF}

\newcommand{\trajtext}{\textcolor{trajYellow}{co}\textcolor{trajRed}{lor}\textcolor{trajMagenta}{ed} \textcolor{trajBlue}{li}\textcolor{trajGreen}{nes}}
\DeclareRobustCommand{\figbadge}[2]{\tikz[baseline=(b.base)]\node[fill=#1,text=white,font=\sffamily\bfseries\scriptsize,
    inner xsep=1.6pt,inner ysep=0.8pt,rounded corners=0.6pt](b){#2};}
\newcommand{\cropbadge}[1]{\figbadge{figCropOrange}{#1}}
\definecolor{attnOk}{HTML}{1A9850}\definecolor{attnBad}{HTML}{D73027}
\definecolor{figRgbOrange}{HTML}{D47311}\definecolor{figXyzViolet}{HTML}{6D39C6}
\usepackage[breakable]{tcolorbox}
\definecolor{promptFrame}{HTML}{6B7A8F}\definecolor{promptBack}{HTML}{F7F8FA}
\definecolor{promptTitle}{HTML}{E3E8EF}\definecolor{promptPlaceholder}{HTML}{1F5FBF}
\newtcolorbox[auto counter]{promptbox}[2][]{breakable,
    colback=promptBack, colframe=promptFrame, colbacktitle=promptTitle, coltitle=black,
    boxrule=0.5pt, arc=1.5pt, left=4pt, right=4pt, top=3pt, bottom=3pt, toptitle=1.5pt, bottomtitle=1.5pt,
    fonttitle=\small\bfseries, fontupper=\footnotesize\raggedright, before skip=6pt, after skip=8pt,
    title={Prompt~\thetcbcounter: #2}, #1}
\newcommand{\ph}[1]{\textcolor{promptPlaceholder}{\texttt{\{#1\}}}}  %
\newcommand{\promptlabel}[1]{\textsf{[#1]}}  %
\newcommand{\rubric}[2]{\par\noindent\hangindent=1em\hangafter=1\makebox[1em][l]{\textbf{#1}}#2}  %

\usepackage{xspace}

\definecolor{bred}{RGB}{220,0,0}
\definecolor{mydarkblue}{RGB}{0,0,150}
\usepackage[pagebackref,breaklinks]{hyperref}
\hypersetup{
    colorlinks=true,
    linkcolor=bred,
    citecolor=mydarkblue,
    urlcolor=magenta,
    pdftitle={WorldBind: Explicit Correspondence Makes 4D Composition Easy}
}
\ifdefined\WorldBindReview
  \hypersetup{pdfauthor={}}
\else
  \hypersetup{pdfauthor={Jiahan Zhang; Shaoteng Liu; Tianyu Wang; Chongjian Ge; Soo Ye Kim; Yijun Li; Yuqian Zhou; Zhifei Zhang; Haodong Li; Zhe Lin; Anand Bhattad}}
\fi

\newcommand{\method}{{\fontfamily{ppl}\selectfont WorldBind}\xspace}

\title{\method{}: Explicit Correspondence Makes 4D Composition Easy}

\ifdefined\WorldBindReview
  \author{}
\else
\author{%
Jiahan Zhang$^{1,2}$ \quad
Shaoteng Liu$^{2,\dagger}$ \quad
Tianyu Wang$^{2}$ \quad
Chongjian Ge$^{2}$ \quad
Soo Ye Kim$^{2}$ \quad
Yijun Li$^{2}$\\[3pt]
Yuqian Zhou$^{2}$ \quad
Zhifei Zhang$^{2}$ \quad
Haodong Li$^{2}$ \quad
Zhe Lin$^{2}$ \quad
Anand Bhattad$^{1}$\\[6pt]
$^1$Johns Hopkins University \qquad $^2$Adobe\\[4pt]
{\small $^\dagger$Project lead from Adobe}\\[4pt]
{\small \url{https://worldbind.github.io/}}
}
\fi

\makeatletter
\g@addto@macro\@maketitle{%
  \ifdefined\WorldBindReview\else\vspace{-14pt}\fi
  \noindent\begin{minipage}{\textwidth}
    \centering
    \captionsetup{type=figure}
    \includegraphics[width=\linewidth]{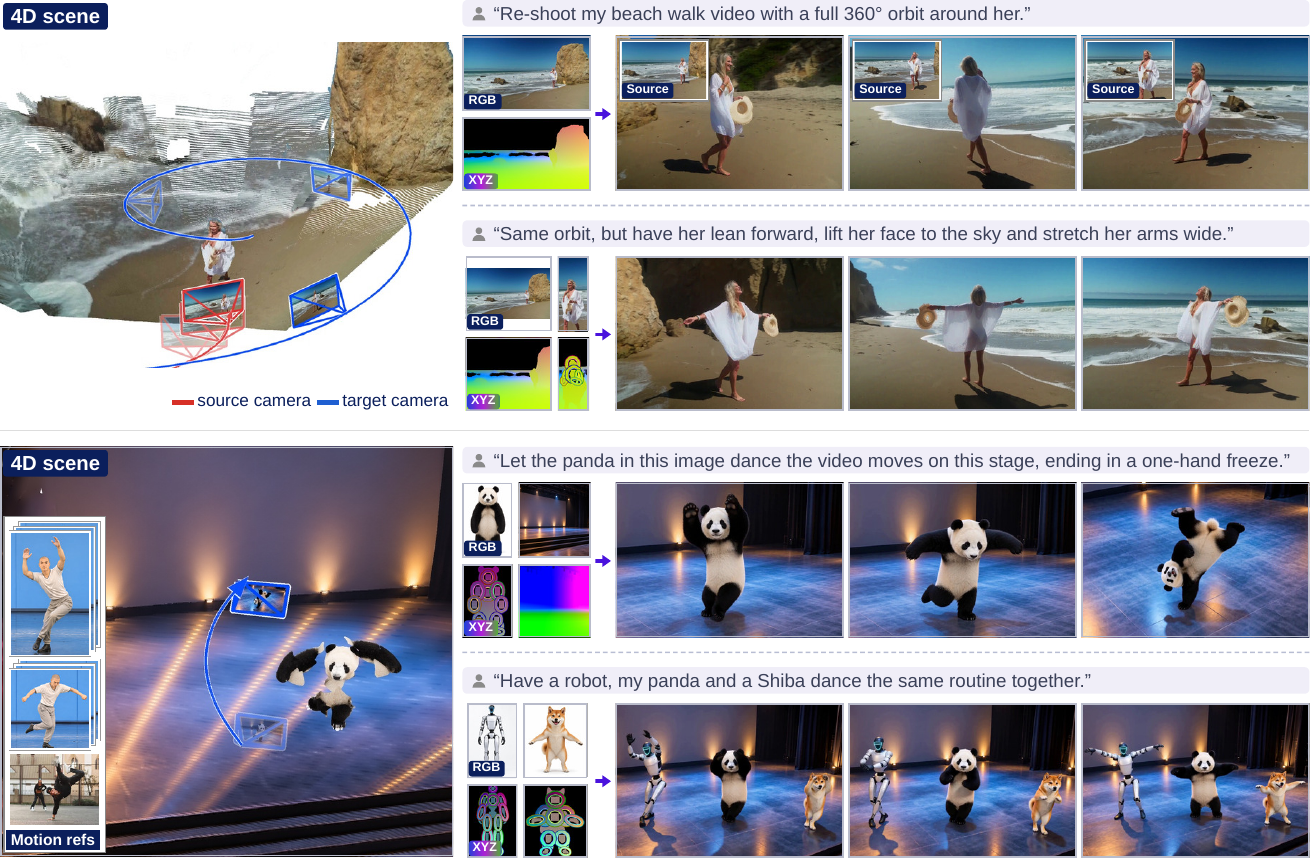}
    \par\vspace{-5pt}  %
    \caption{\textbf{\method{} composes 4D motion through explicit surface correspondence.}
    Each block shares one editable 4D scene (left).
    Each row pairs a user instruction with RGB references for appearance and XYZ references for surface correspondence, and shows the generated frames (right).
    \textbf{Top:} from one beach video, \method{} re-shoots the walk along a $360^\circ$ orbit instead of the source camera (first row).
    It can also edit her upper-body motion under the same orbit (second row).
    \textbf{Bottom:} motion from user reference videos and a freeze-pose image drives a panda from a single reference image along a new camera path (first row).
    The same motion then composes a robot, the panda, and a Shiba from separate references (second row).}
    \label{fig:teaser}
\end{minipage}
\par\vspace{1em}
}
\makeatother

\begin{document}
\maketitle
\begin{abstract}
4D composition places subjects from image and video references in a shared scene and controls their motion and the camera.
Existing methods address these tasks with separate models.
We observe that a pretrained video model renders reference appearance well but often struggles to match each region of a guidance video to the correct reference.
Building on this observation, we introduce \method{}, a single model for 4D composition that makes this correspondence explicit.
Paired RGB and XYZ inputs make this correspondence explicit: RGB provides appearance, while shared world coordinates encoded as colors link guidance videos to reference images.
We train the model on monocular videos alone with cross-time reprojection, which renders each guidance frame from content observed at other frames.
This removes the copying shortcut and needs no authored controls or paired editing data.
At inference, an LLM agent helps users author the 4D scene in Blender.
One model performs six tasks, surpasses specialized methods on camera retargeting and motion editing, and outperforms standard fine-tuning with fewer training iterations.
\ifdefined\WorldBindReview\else
Our project website is \url{https://worldbind.github.io/}.
\fi
\vspace{-8pt}%
\end{abstract}
    
\section{Introduction}
\label{sec:intro}

\begin{figure*}[t]
    \centering
    \includegraphics[width=\textwidth]{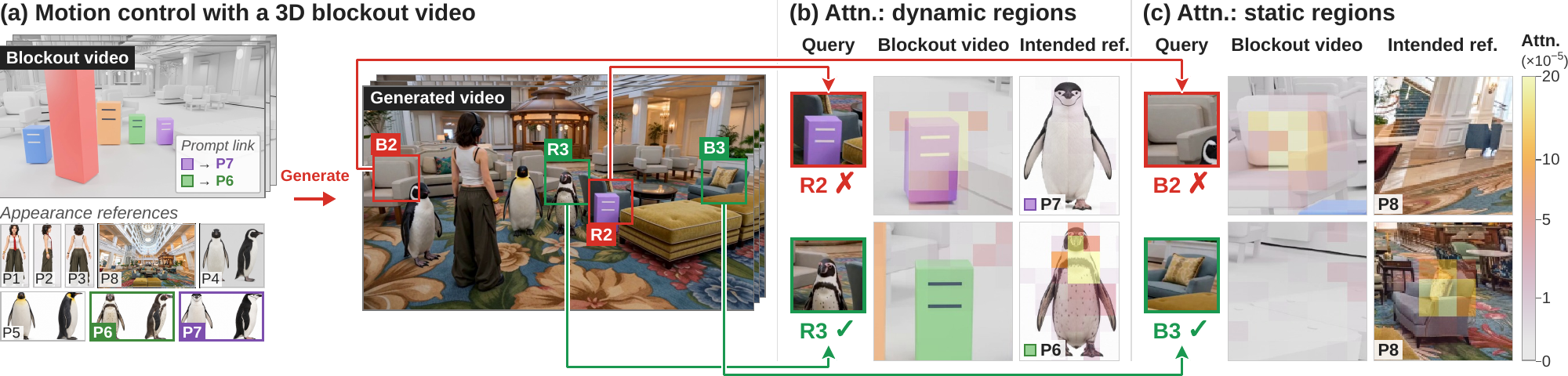}
    \figcapcompact
    \caption{\textbf{Why explicit correspondence is needed.}
    \textbf{(a)}~A multi-reference video model (MiniMax-H3) receives a 3D blockout video and appearance references P1--P8, and only the prompt links each blockout box to its reference.
    \textbf{(b, c)}~Attention from query regions of the first generated frame to the blockout video and to the intended reference.
    Regions that attend to their reference are rendered correctly (\figbadge{attnOk}{R3}, \figbadge{attnOk}{B3}).
    Regions that attend mainly to the same location in the blockout video copy it (\figbadge{attnBad}{R2}, \figbadge{attnBad}{B2}), so a purple box replaces the Chinstrap penguin.
    The model can render the references, but it often fails to find which reference belongs to each region with only text prompt guidance.
    \method{} therefore makes this correspondence explicit and easy to follow.}
    \label{fig:teaser_attention}
    \figendcompact
\end{figure*}

Filmmakers compose a shot by deciding the framing, how subjects are posed and move, and how the camera moves.
Consider the examples in Fig.~\ref{fig:teaser}.
We may want to re-shoot a beach walk with a camera orbiting the
walker, then change her motion along the same camera path.
Or we may want a panda to perform a dance from reference videos,
then bring a robot and a dog into the scene to dance alongside it.
These tasks combine appearance from images and videos with specified
camera and object motion in a shared 3D scene.
We call this process \emph{4D composition}.

Video generation models can now synthesize realistic scenes and
diverse motions from text and visual
references~\cite{wan2025,minimax2026h3,bytedance2026seedance2}.
However, composing these inputs into a shot with the intended
appearance and motion remains difficult.
Existing methods address individual tasks with dedicated
controls, such as camera poses~\cite{he2024cameractrl},
4D point clouds~\cite{lin2026vista4d,lan2026holo4d}, or point
trajectories~\cite{wang2025ati,chu2025wanmove,namekata2026gowiththetrack}.
Recent methods control camera and object motion jointly through 4D geometry~\cite{zheng2026versecrafter,2026Gencine,2026-4Director},
but each still covers only part of these tasks.
We argue that these tasks share a common requirement:
the model must associate each surface in the generated video with the reference
that provides its appearance.
In the dance example (Fig.~\ref{fig:teaser}), several dancers can follow the same
routine while keeping their appearances.
Making this correspondence explicit lets one model compose
appearance and motion easily.

Fig.~\ref{fig:teaser_attention} shows why this association matters.
The motion of the penguins is specified by a \emph{blockout video}, in which untextured shapes stand in for the subjects.
Models such as MiniMax-H3 can follow such videos together with appearance references, but must infer their association from text.
Our attention analysis of MiniMax-H3 shows that regions attending to the intended reference reproduce its appearance, 
while others copy the blockout geometry: a purple box replaces the intended penguin.
This suggests that establishing correspondence is a bottleneck,
even when the model can render the reference appearance.

We introduce \method{}, a unified framework that composes appearance,
object motion, and camera motion from image and video references.
Camera retargeting, motion editing, motion transfer, and
multi-reference composition are all expressed as 4D scenes.
One model then handles all of them with one representation that
explicitly links reference appearance to the intended motion.
We render each scene along its camera path as paired
RGB and XYZ guidance videos and encode the reference images in
the same way.
RGB gives appearance, and XYZ encodes coordinates in a shared world frame as colors.
Static surfaces keep their coordinate colors across views,
which links reference images to guidance videos.
For moving surfaces, we use \emph{motion handles}, small local regions
that move approximately rigidly.
Each handle encodes its current position and its position at
first appearance, which links it to the reference images.

Training needs matched controls and target videos,
which are costly to author.
We instead reconstruct scenes and motion from monocular videos
with 3D foundation models~\cite{vipe,dav3,vggt-omega,sam2,cowtracker},
render the reference images and guidance videos, and keep the original video as
the target.
Complete renders, however, would reveal the target and let the model simply copy it.
Our \emph{cross-time reprojection} therefore renders each guidance frame
from content observed at other frames.
The guidance then matches the target geometry but not its exact pixels, which removes the copying shortcut.
Since the inputs expose only parts of each object, users can move selected
regions at inference and let the model infer how the rest moves.
This self-supervised formulation supports camera retargeting and
motion editing without paired source and edited videos.

We feed these conditions through the reference inputs of MiniMax-H3 and train only LoRA adapters.
During inference, the adapted model sets layout and motion in early denoising steps.
We then disable the adapters and let the pretrained model refine appearance.
For authoring, we lift user assets into point clouds in Blender,
where an LLM agent edits 3D motion from
natural-language instructions.

One checkpoint performs six tasks without task-specific
training and surpasses specialized models on camera retargeting
and motion editing.
Our training and inference strategy also achieves better performance than standard fine-tuning while requiring fewer training iterations.

In summary, our contributions are:
(1) a \textbf{unified identity and motion representation} that supports any 4D composition task by linking reference appearance to 3D motion;
(2) \textbf{self-supervised learning with cross-time reprojection}, which uses
reconstructed videos without manually authored controls or paired
editing data; and
(3) an \textbf{agent-assisted creation workflow} for easily composing
appearance and motion across images and videos.

\section{Related Work}
\label{sec:related_work}

\paragraph{Motion control in video diffusion.}
Camera control has moved from pose conditioning~\cite{wang2024motionctrl,he2024cameractrl,he2025cameractrl2} to renders of explicit 3D content~\cite{ren2025gen3c,sun2025dimensionx,zhou2025stable}, and reshooting methods re-render existing videos along new camera paths~\cite{vanhoorick2024gcd,yu2025trajectorycrafter,cao2026freeorbit4d,lin2026vista4d,lan2026holo4d,li2026cameraanything,chen2026depthdirector}.
Object motion is usually given by 2D drags and trajectories~\cite{yin2023dragnuwa,wu2024draganything,dragentity2024,wang2025ati,chu2025wanmove,Li2025FlashMotion} or point tracks~\cite{geng2024motionprompting,li2025magicmotion,shi2024motioni2v,singer2025timetomove,karaev2024cotracker,doersch2023tapir,harley2025alltracker}.
Depth-aware and 6DoF trajectories~\cite{fu20243dtrajmaster,wang2025levitor,wang2024objctrl25d,xing2025motioncanvas} and spatial blocking~\cite{bhat2026loosecontrolvideo} provide 3D control.
Video motion editing uses point tracks~\cite{2026-editbytrack,shin2026thinkerbell} or proxy-to-real transfer~\cite{song2026vmedit}.
Other methods control the camera and objects jointly through rendered meshes, point clouds, boxes, or tracks~\cite{chen2025perception,zhang2025i2v3d,cao2025uni3c,zheng2026vidcraft3,gu2025diffusionshader,wang2025cinemaster,zhang2026symphomotion,zhang2026flextraj,namekata2026gowiththetrack,zheng2026versecrafter,2026-4Director,2026Gencine,li2026streamctrl}, decouple camera and object motion~\cite{liu2026moright,vu2026tracknoise}, or predict geometry along with the video~\cite{fang2025worldreel}.
Tri-Prompting~\cite{zhou2026triprompting} also uses XYZ maps, but only for the background.
These controls specify where content moves but not which reference it comes from, and each covers only part of our tasks.

\paragraph{Reference-to-video generation.}
Control adapters~\cite{zhang2023controlnet,mou2024t2iadapter,controlnext2024,ctrladapter2024} and all-in-one models~\cite{jiang2025vace} add spatial conditions to pretrained generators.
Recent multimodal models~\cite{minimax2026h3,bytedance2026seedance2,cong2026omnixref,lynnreal2026omni} take image, video, and audio references and can follow a 3D blockout video~\cite{prowbench2026,jiang2026previsworldbench}.
They pair each blockout object with its reference through the prompt, which often fails (Fig.~\ref{fig:teaser_attention}).
\method{} enhances this text-based pairing with explicit correspondence.

\paragraph{Video world models.}
Video world models predict future observations from past frames and actions, so users can interact with the generated environment~\cite{bruce2024genie}.
Recent models support interactive navigation and long-horizon generation~\cite{wang2026matrixgame3,sun2025worldplay,mao2025yume,gao2026lingbotworld2,huang2026solarwm,zhao2026minwm,xiao2025worldmem,wang2025evoworld,zhang2025worldinworld}, and others simulate robot actions and task instructions~\cite{nvidia2025cosmos,yang2023unisim,zhu2024irasim,guo2025ctrlworld}.
To improve control, recent works guide world evolution with editable scenes or executable programs~\cite{luo2026mundo,chen2026codeworldmodel,huang2026programmable,chi2026agentgarten,chang2026mave,gong2026proxyverse}, and proxy-conditioned generators render this structure into detailed videos~\cite{xu2026proxy2world,edenlive2026,fang2026solarrenderer}.
\method{} similarly generates videos from an agent-authored 4D scene, but composes the scene from partial observations in reference images and videos.
Explicit correspondence keeps the generated video consistent with these references.
Our model infers motion in unguided regions, so users need not author detailed per-part motion as in programs.

\section{Method}
\label{sec:method}
\begin{figure*}[t]
    \centering
    \includegraphics[width=\textwidth]{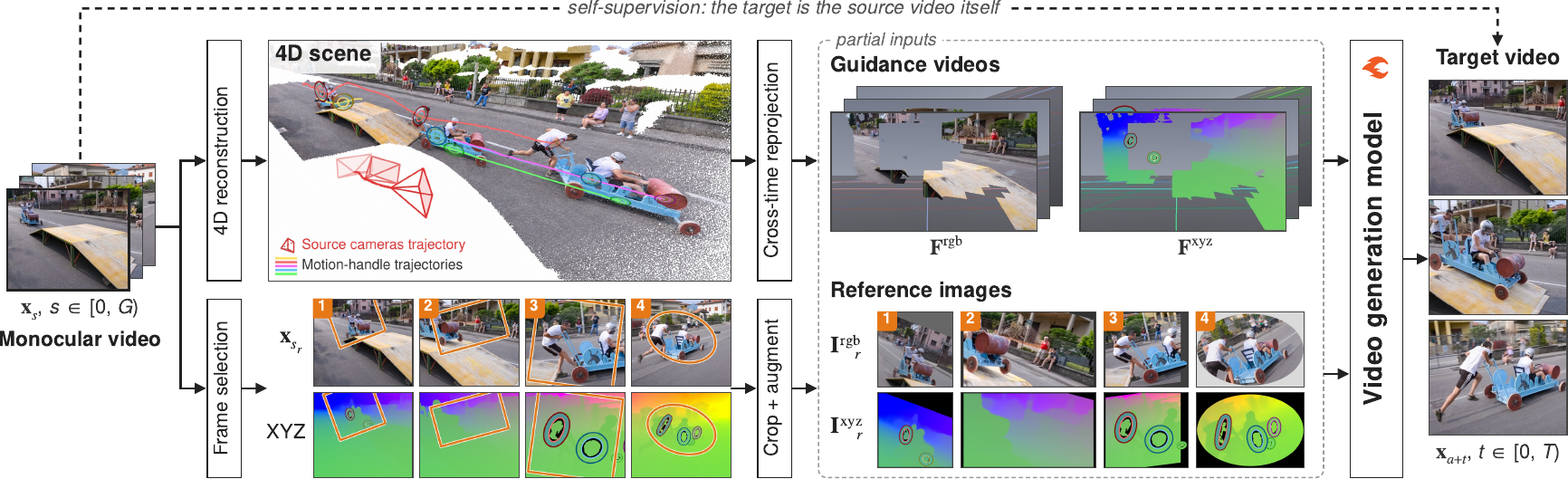}
    \figcapcompact
    \caption{\textbf{Training framework of \method{}.}
    We reconstruct a 4D scene with static points, \textcolor{figCamRed}{source cameras}, and motion handles from the source video $\{\mathbf{x}_s\}_{s=0}^{G-1}$.
    The 4D scene shows four motion handles, \hRed{} on the pushing person and \hYellow{}, \hBlue{}, and \hGreen{} on the kart.
    Each handle is drawn at the source frames where it is active, and \trajtext{} show the handle trajectories.
    \textcolor{figCropOrange}{Orange outlines} mark the reference crops, and the badges \cropbadge{1}--\cropbadge{4} pair each crop with its reference image.
    Crops of selected source frames $\mathbf{x}_{s_r}$ and their XYZ maps are jointly augmented into the reference pairs $(\mathbf{I}^{\mathrm{rgb}}_r,\mathbf{I}^{\mathrm{xyz}}_r)$.
    These partial inputs and the text prompt condition the video generation model.
    The model learns to generate the complete original frames $\{\mathbf{x}_{a+t}\}_{t=0}^{T-1}$, so the source video itself supervises training.}
    \label{fig:training_example}
    \figendcompact
\end{figure*}
\begin{quote}
\itshape
\small
``Correspondence, correspondence, correspondence!''
\raggedleft\\
--- Takeo Kanade
\vspace{-5pt}
\end{quote}
\paragraph{Overview.}
\method{} generates a target video from a text prompt, $R$ RGB/XYZ reference image pairs, and two RGB/XYZ guidance videos.
All visual inputs come from one 4D scene, which stores static geometry and moving regions as point clouds in a shared world frame.
The reference images show what each surface looks like, and the guidance videos show where it appears in every target frame (Sec.~\ref{sec:method:representation}).
In training, we reconstruct the 4D scene from a monocular video and mask it in space and time, so the model learns to complete the video from partial inputs (Sec.~\ref{sec:method:data}).
Sec.~\ref{sec:method:h3} adapts MiniMax-H3~\cite{minimax2026h3} to these inputs.
At inference, an LLM agent authors the scene in Blender, and we convert it to the training format (Sec.~\ref{sec:method:inference}).

\subsection{Unified Identity and Motion Representation}
\label{sec:method:representation}

\paragraph{Shared world frame.}
All geometry is expressed in one world coordinate system.
For a reconstructed video, the first camera defines this frame, and authored assets are placed in it.
A target frame $\mathbf{x}_t$ has intrinsics $\mathbf{K}_t$ and world-to-camera pose $(\mathbf{R}_t,\mathbf{t}_t)$.
A world point $\mathbf{p}$ projects to the pixel
\begin{equation}
    \mathbf{u}_t(\mathbf{p})
    = \pi\!\left(\mathbf{K}_t
    \left(\mathbf{R}_t\mathbf{p}+\mathbf{t}_t\right)\right),
    \label{eq:worldbend:projection}
\end{equation}
where $\pi$ is perspective division.
An XYZ map stores the world coordinate of each pixel as a color $\mathcal{N}(\mathbf{p})$.
All XYZ inputs of a sample share normalization $\mathcal{N}$ (Supplement~\ref{supp:worldbend:encoding}), so a point has the same color in every input.

\paragraph{Static and moving content.}
Following GenCine~\cite{2026Gencine}, we encode static and moving content differently.
A static point keeps its world coordinate as the camera moves, so its XYZ color gives both its position and its identity.
A moving point changes its coordinate, so its current color cannot identify it across frames.
We therefore represent moving content with \emph{motion handles}, small local regions that move approximately rigidly and together approximate complex motion piecewise.
Handle $i$ is first observed at its birth frame $b_i$.
At frame $t$, it has support $\mathcal{H}_{t,i}=\{\mathbf{p}_{t,j}\mid j\in\mathcal{I}_{t,i}\}$, where $\mathbf{p}_{t,j}$ is the world position of tracked point $j$.
GenCine renders separate background-XYZ, foreground-XYZ, and identity maps, and we merge them into one XYZ map.
Each handle center stores its current XYZ, which describes its motion.
A surrounding ring stores its XYZ at the birth frame $b_i$, which links it to the reference images.
The ring follows the handle through a local image-space mapping.
Two boundary colors, fixed per handle, delimit the ring and identify the handle in all inputs.
The paired RGB map stores measured appearance only on static geometry and handle centers.

\paragraph{Guidance videos $\mathbf{F}^{\mathrm{rgb}}$ and $\mathbf{F}^{\mathrm{xyz}}$.}
We render the 4D scene along the target camera path, so both guidance videos follow the target timeline.
Each visible point is drawn at $\mathbf{u}_t(\mathbf{p})$ in both frames.
$\mathbf{F}^{\mathrm{rgb}}_t$ stores its measured color and $\mathbf{F}^{\mathrm{xyz}}_t$ its encoded coordinate, so the two frames give appearance and identity at aligned pixels.
Pixels without geometry show a Blender-like viewport whose gradients and ground grid give depth and camera-motion cues in sparse scenes.
We also discard points seen from behind or at grazing angles (Supplement~\ref{supp:worldbend:representation}).

\paragraph{Reference images $\mathbf{I}^{\mathrm{rgb}}_r$ and $\mathbf{I}^{\mathrm{xyz}}_r$.}
Each reference pair is a crop of an observed image and its XYZ map, taken from a source frame $\mathbf{x}_{s_r}$ in training and from a user image or video frame at inference.
Each pair shows objects at one time and view, while the guidance videos specify their motion over the target timeline.
Since both share the world frame and encoding, matching colors link each guided surface to its reference.
Supplement~\ref{supp:worldbend:representation} gives the rendering details.

\subsection{Cross-Time Reprojection for Self-Supervision}
\label{sec:method:data}

We learn 3D motion control from monocular videos (Fig.~\ref{fig:training_example}).
We reconstruct a 4D scene from a source video, render reference images and guidance videos from it, and use the original video as the target.
If a guidance frame shows pixels of its own target frame, the model can copy them instead of learning correspondence.
We therefore use \emph{cross-time reprojection}, which renders each guidance frame from content observed at other frames (Supplement~\ref{supp:worldbend:masking} compares it with inpainting-style masking).

\paragraph{4D scene reconstruction.}
The source video $\{\mathbf{x}_s\}_{s=0}^{G-1}$ is a longer clip containing the target video $\{\mathbf{x}_{a+t}\}_{t=0}^{T-1}$ ($0\leq a$, $a+T\leq G$).
Frames outside the target video add extra observations.
We estimate depth and camera parameters with ViPE~\cite{vipe} and Depth Anything 3~\cite{dav3}, or jointly with VGGT-Omega~\cite{vggt-omega}.
SAM2~\cite{sam2} and CoWTracker~\cite{cowtracker} provide object masks and 2D point tracks.
Lifting them to world space gives a static point cloud and 3D trajectories of moving regions (settings in Supplement~\ref{supp:worldbend:reconstruction}).

\paragraph{Cross-time reprojection.}
We draw a few anchor frames $\mathcal{Q}=\{e_0<e_1<\dots<e_n\}$ from the whole source video, with $e_0=0$.
For guidance frame $t$, static content comes from one or two anchor frames near source time $a+t$.
We remove a padded box around the dynamic objects in these anchor frames, so their old positions do not leak into the frame.
Moving content comes from motion handles, and handle $i$ is born at an anchor frame $b_i\in\mathcal{Q}$.
Each guidance pixel thus shows a point where it is at time $a+t$, but with the color it had at another frame $s$:
\begin{equation}
    \mathbf{F}^{\mathrm{rgb}}_t\bigl(\mathbf{u}_t(\mathbf{p}_{a+t})\bigr)=\mathbf{x}_{s}\bigl(\mathbf{u}_{s}(\mathbf{p}_{s})\bigr),
    \label{eq:worldbend:cross-time}
\end{equation}
where $\mathbf{p}_{a+t}$ and $\mathbf{p}_{s}$ are the world positions of the point at times $a+t$ and $s$.
The left side is the pixel of the point in target frame $t$ (Eq.~\eqref{eq:worldbend:projection}), and the right side is its observed color in source frame $s$.
Frame $s$ is always an anchor frame, namely the anchor $e\in\mathcal{Q}$ that observed a static point or the birth frame $b_i$ of a handle point.
$\mathbf{F}^{\mathrm{xyz}}_t$ stores the encoded coordinates at the same pixels, and each handle ring stores the XYZ at $b_i$.
As a result, the background stays fixed in world coordinates while the objects move, and handles appear and disappear at anchor frames (Fig.~\ref{fig:4d_masking} in the supplement).

Cross-time reprojection matters for two reasons.
First, it removes the copying shortcut.
Since $s$ usually differs from $a+t$, the rendered colors differ from the target in pose, lighting, motion blur, and occlusion.
The guidance thus fixes where each surface goes and which reference it belongs to, while the model must retrieve its appearance from the references. This is exactly the correspondence we want it to learn.
Second, it matches inference, where the guidance is rendered from content captured at another time or in another image or video and moved along a new path.
Camera retargeting and video motion editing are direct instances, reprojecting source content along a new camera path or with edited handle motion, so they need no task-specific training.

\paragraph{Partial exposure.}
We also limit how much of the scene the inputs expose.
Reference images are cropped from frames across the whole source video, including the target video, and each crop is chosen to add new content.
In the guidance videos, static geometry seen in the reference images is always rendered, while other regions appear only with a small probability.
Handles cover only part of each object, and at each anchor frame active handles may retire and new ones take their place.
The model thus learns to infer the motion of parts without handles, so users can control an object through a few handles.
Supplements~\ref{supp:worldbend:masking} and~\ref{supp:worldbend:reference-augmentation} give the sampling rules and augmentation settings.

\subsection{Model Adaptation and Conditioning}
\label{sec:method:h3}

\begin{figure*}[t]
    \centering
    \includegraphics[width=\textwidth]{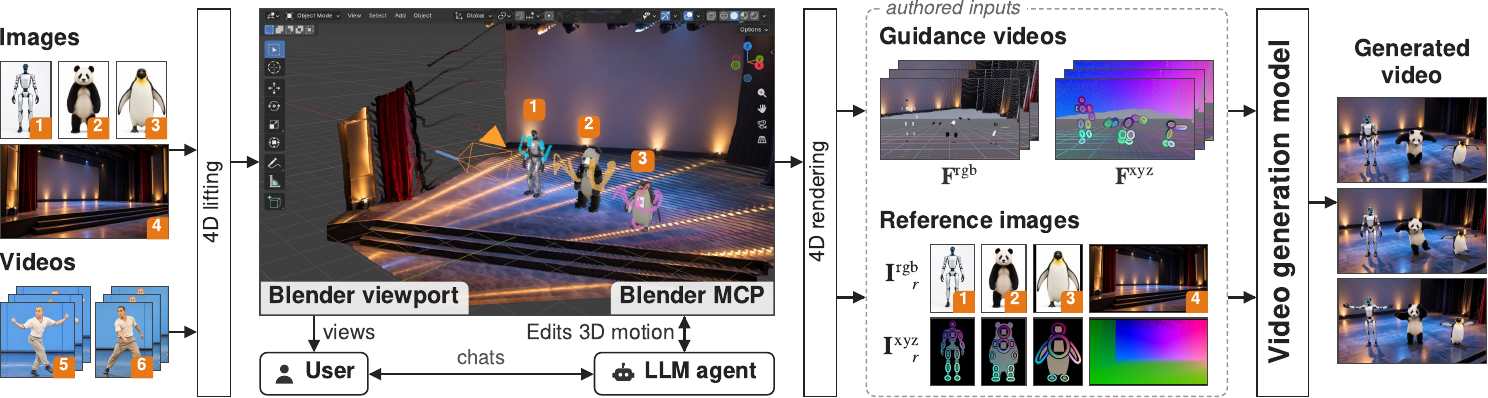}
    \figcapcompact
    \caption{\textbf{Agent-assisted 4D scene authoring at inference.}
    Image and video assets (Badges \cropbadge{1}--\cropbadge{6}) are lifted into point clouds in one world frame and assembled into a 4D scene in Blender.
    Following the user's instructions, an LLM agent edits the scene through Blender MCP tools, and the user reviews the result in the Blender viewport.
    The training renderer converts the authored scene into the guidance videos $\mathbf{F}^{\mathrm{rgb}}$ and $\mathbf{F}^{\mathrm{xyz}}$ and the reference pairs $(\mathbf{I}^{\mathrm{rgb}}_r,\mathbf{I}^{\mathrm{xyz}}_r)$, which condition the model.}
    \label{fig:worldbend:workflow}
    \figendcompact
\end{figure*}

\paragraph{Conditioning.}
We reuse the native reference inputs of MiniMax-H3.
Its frozen VAE encoder $\mathcal{E}$ encodes each reference pair as $\mathbf{z}^{\mathrm{rgb}}_r=\mathcal{E}(\mathbf{I}^{\mathrm{rgb}}_r)$ and $\mathbf{z}^{\mathrm{xyz}}_r=\mathcal{E}(\mathbf{I}^{\mathrm{xyz}}_r)$, and the guidance videos as $\mathbf{Z}^{\mathrm{rgb}}=\mathcal{E}(\mathbf{F}^{\mathrm{rgb}})$ and $\mathbf{Z}^{\mathrm{xyz}}=\mathcal{E}(\mathbf{F}^{\mathrm{xyz}})$.
With the text tokens $\mathbf{T}$, the patchified input sequence is
\begin{equation}
    \mathbf{Z}=\bigl[\mathbf{T},(\mathbf{z}^{\mathrm{rgb}}_r,\mathbf{z}^{\mathrm{xyz}}_r)_{r=0}^{R-1},\mathbf{Z}^{\mathrm{rgb}},\mathbf{Z}^{\mathrm{xyz}},\mathbf{a}_{\tau},\mathbf{z}_{\tau}\bigr],
    \label{eq:worldbend:packing}
\end{equation}
where $\tau$ is the diffusion time and $\mathbf{z}_{\tau}$ holds the noisy target-video tokens.
H3 also requires an audio stream $\mathbf{a}_{\tau}$, filled with a null-audio latent without audio supervision.
The two images of a reference pair share spatial positions and receive adjacent temporal positions, and the guidance videos occupy two consecutive native reference-video spans (Supplement~\ref{supp:worldbend:positions}).
We train LoRA adapters~\cite{hu2021lora} in the attention and feed-forward layers of the main transformer and freeze other weights.
A training shift of $10$ focuses training on high-noise timesteps, which determine layout and motion.

\paragraph{Training-time guidance.}
The released H3 model is distilled from classifier-free guidance (CFG)~\cite{ho2022cfg}, so a single conditional pass already gives a guided prediction.
Standard flow-matching SFT regresses this prediction onto the unguided velocity, which degrades quality, so we instead supervise it with a guided target.
We use two conditioning groups with scales $c_{\mathrm{S}},c_{\mathrm{R}}\geq 1$: the \emph{semantic} group is the text $\mathbf{T}$, and the \emph{VAE-reference} group contains the reference-image and guidance-video latents.
Let $\mathbf{v}_{\mathrm{SR}}$ be the prediction with both groups. $\mathbf{v}_{\mathrm{R}}$ replaces $\mathbf{T}$ with a fixed negative embedding, and $\mathbf{v}_{\varnothing}$ also drops the VAE-reference tokens.
Two-scale CFG combines a conditional velocity $\mathbf{v}$ as $\mathbf{v}_{\varnothing}+c_{\mathrm{R}}(\mathbf{v}_{\mathrm{R}}-\mathbf{v}_{\varnothing})+c_{\mathrm{S}}(\mathbf{v}-\mathbf{v}_{\mathrm{R}})$.
We treat $\mathbf{v}_{\mathrm{SR}}$ as this guided output and solve for the conditional velocity it implies:
\begin{equation}
    \widetilde{\mathbf{v}}
    = \frac{1}{c_{\mathrm{S}}}\Bigl[
        \mathbf{v}_{\mathrm{SR}}
        +(c_{\mathrm{R}}-1)\,\bar{\mathbf{v}}_{\varnothing}
        +(c_{\mathrm{S}}-c_{\mathrm{R}})\,\bar{\mathbf{v}}_{\mathrm{R}}
    \Bigr],
    \label{eq:worldbend:training-cfg}
\end{equation}
where $\bar{\mathbf{v}}=\operatorname{sg}(\mathbf{v})$ stops gradients.
We train with the flow-matching loss $\mathcal{L}=w(\tau)\,\lVert\widetilde{\mathbf{v}}-\mathbf{v}^{\star}\rVert_2^2$, where $\mathbf{v}^{\star}$ is the velocity target and $w(\tau)$ is the loss weight of H3.

\paragraph{Two-stage inference.}
Since the adapted model is trained only on monocular videos, we run it only for the first $k$ of $N$ denoising steps with the full sequence in Eq.~\eqref{eq:worldbend:packing}, which mainly determine layout and motion.
We then disable the LoRA adapters, so the strong prior of the pretrained model refines appearance in the remaining $N-k$ steps from $\mathbf{z}_{\tau_k}$ with the native conditioning of H3,
\begin{equation}
    \mathbf{Z}'=\bigl[\mathbf{T}',(\mathbf{z}^{\mathrm{rgb}}_r)_{r=0}^{R-1},\mathbf{Z}^{\mathrm{src}},\mathbf{a}_{\tau},\mathbf{z}_{\tau}\bigr].
    \label{eq:worldbend:two-stage}
\end{equation}
Eq.~\eqref{eq:worldbend:two-stage} keeps the RGB references and drops the XYZ inputs. $\mathbf{T}'$ is the second-stage prompt, and the optional $\mathbf{Z}^{\mathrm{src}}$ encodes real source videos when a task provides them.

\subsection{Agent-Assisted 4D Scene Authoring}
\label{sec:method:inference}

At inference, the user composes the 4D scene in Blender instead of sampling it from a training clip (Fig.~\ref{fig:worldbend:workflow}).

\paragraph{Assembling the 4D scene.}
The scene is a set of point clouds in the world frame, starting from a reconstructed video or an empty canvas.
\emph{Reconstructed videos} reuse the training reconstruction of Sec.~\ref{sec:method:data}.
\emph{Image assets} are lifted with MoGe-2~\cite{wang2025moge2} depth, optionally restricted to objects segmented by SAM~3~\cite{carion2025sam3}.
\emph{Video assets} are reconstructed with VGGT-Omega~\cite{vggt-omega}, segmented by a text prompt, and point-tracked.
Every point keeps its source pixel and source frame, so its measured color and source XYZ remain available for rendering.

\paragraph{Authoring and conversion.}
In Blender, the scene is split into static regions and motion handles.
Each handle follows keyframed rigid motion or the tracked motion of a reconstructed object, optionally rigidly edited, and the camera follows any authored path.
An LLM agent performs these edits from natural-language instructions through Blender MCP tools and our add-on.
It checks the result through the camera and writes prompts that cite each reference, and the user can inspect and change every edit.
On submission, we build the inputs with the training renderer and encoding, but replace every random step of Sec.~\ref{sec:method:data} with authored content.
Supplement~\ref{supp:worldbend:tasks} details the inputs of each task.

\section{Experiments}
\label{sec:experiments}

\begin{table*}[t]
\centering
\caption{\textbf{Image-to-video motion control.}
R-PSNR and R-LPIPS are computed around controlled object tracks.
Rot.\ and Trans.\ are mean camera rotation (degrees) and translation errors.
EPE is mean track endpoint error (pixels), and PCK@1\% is the fraction of correct points.
VBench~\cite{huang2024vbench} scores are subject (Subj.) and background (Bkg.) consistency, motion smoothness (Motion), and text consistency (Text).
Rows below the thin rule apply our training recipe to Wan2.1 and to MiniMax-H3 (\method{}).}
\label{tab:experiments:i2v}
\tabcapcompact
\footnotesize
\setlength{\tabcolsep}{3.5pt}
\begin{tabular}{@{}l cc cc cc cc cccc@{}} 
\toprule
& \multicolumn{2}{c}{Fidelity} & \multicolumn{2}{c}{Region fidelity} & \multicolumn{2}{c}{Camera} & \multicolumn{2}{c}{Track} & \multicolumn{4}{c}{VBench} \\
\cmidrule(lr){2-3}\cmidrule(lr){4-5}\cmidrule(lr){6-7}\cmidrule(lr){8-9}\cmidrule(l){10-13}
Method & PSNR$\uparrow$ & LPIPS$\downarrow$ & R-PSNR$\uparrow$ & R-LPIPS$\downarrow$ & Rot.$\downarrow$ & Trans.$\downarrow$ & EPE$\downarrow$ & PCK@1\%$\uparrow$ & Subj.$\uparrow$ & Bkg.$\uparrow$ & Motion$\uparrow$ & Text$\uparrow$ \\
\midrule
Wan-Move~\cite{chu2025wanmove} & 16.10 & 0.343 & 18.58 & 0.213 & 3.52 & 0.418 & 12.89 & 0.592 & 0.909 & 0.935 & 0.971 & 0.2134 \\
ATI~\cite{wang2025ati} & 16.85 & 0.335 & 19.37 & 0.198 & 4.19 & 0.384 & 10.26 & 0.641 & 0.911 & 0.937 & 0.971 & 0.2143 \\
SymphoMotion~\cite{zhang2026symphomotion} & 15.86 & 0.390 & 17.81 & 0.260 & 4.21 & 0.427 & 48.78 & 0.300 & 0.896 & 0.935 & 0.967 & 0.2148 \\
VerseCrafter~\cite{zheng2026versecrafter} & 14.87 & 0.426 & 17.03 & 0.279 & 5.59 & 0.525 & 41.98 & 0.333 & 0.910 & 0.936 & \underline{0.973} & \underline{0.2150} \\
Go-w-Track~\cite{namekata2026gowiththetrack} & 16.75 & 0.335 & 19.32 & 0.199 & 4.49 & 0.392 & 9.45 & 0.705 & 0.901 & 0.933 & 0.969 & 0.2128 \\
4Director~\cite{2026-4Director} & 16.37 & 0.348 & 18.73 & 0.216 & 3.93 & 0.392 & 14.69 & 0.570 & \underline{0.913} & 0.938 & 0.972 & 0.2147 \\
GenCine~\cite{2026Gencine} & 16.47 & 0.344 & 18.89 & 0.213 & 3.35 & 0.343 & 7.21 & \underline{0.817} & 0.906 & 0.935 & 0.971 & 0.2138 \\
\cmidrule(l{2pt}r{2pt}){1-13}
Wan2.1 (Ours) & \underline{17.39} & \underline{0.320} & \underline{20.79} & \underline{0.163} & \underline{3.21} & \underline{0.324} & \underline{7.15} & 0.808 & 0.908 & \underline{0.939} & \textbf{0.975} & \underline{0.2150} \\
\method{} (Ours) & \textbf{17.50} & \textbf{0.312} & \textbf{20.96} & \textbf{0.150} & \textbf{3.01} & \textbf{0.300} & \textbf{6.67} & \textbf{0.855} & \textbf{0.914} & \textbf{0.940} & \textbf{0.975} & \textbf{0.2166} \\
\bottomrule
\end{tabular}
\tabendcompact
\end{table*}

\begin{table*}[t]
\footnotesize
\begin{minipage}[t]{0.64\textwidth}
\centering
\caption{\textbf{Camera retargeting.}
ATE is the absolute camera-center error. RPE-T and RPE-R are relative translation and rotation errors (RMSE, with RPE-R in degrees).
Text and Img.\ are the VBench text consistency and imaging quality.}
\label{tab:experiments:camretarget}
\tabcapcompact
\vspace{-0.75em}
\setlength{\tabcolsep}{2pt}
\resizebox{\linewidth}{!}{%
\begin{tabular}{@{}l ccccc ccccc@{}}
\toprule
& \multicolumn{5}{c}{Large viewpoint change} & \multicolumn{5}{c}{Small viewpoint change} \\
\cmidrule(lr){2-6}\cmidrule(l){7-11}
Method & RPE-R$\downarrow$ & ATE$\downarrow$ & RPE-T$\downarrow$ & Text$\uparrow$ & Img.$\uparrow$ & RPE-R$\downarrow$ & ATE$\downarrow$ & RPE-T$\downarrow$ & Text$\uparrow$ & Img.$\uparrow$ \\
\midrule
Holo4D-14B~\cite{lan2026holo4d} & \underline{2.55} & \underline{0.796} & \underline{0.080} & \textbf{0.218} & 0.597 & 0.326 & 0.755 & 0.047 & \textbf{0.250} & 0.669 \\
Vista4D~\cite{lin2026vista4d} & 2.66 & 1.116 & 0.085 & \underline{0.207} & \underline{0.663} & \underline{0.273} & \underline{0.558} & \underline{0.044} & 0.247 & \underline{0.683} \\
CameraAnything~\cite{li2026cameraanything} & 7.16 & 1.202 & 0.192 & 0.181 & 0.659 & 0.363 & 1.327 & 0.158 & 0.235 & 0.676 \\
DepthDirector~\cite{chen2026depthdirector} & 4.26 & 2.169 & 0.454 & 0.152 & 0.497 & {0.420} & {1.500} & {0.180} & {0.230} & {0.650} \\
\midrule
\method{} (Ours) & \textbf{0.47} & \textbf{0.359} & \textbf{0.040} & \textbf{0.218} & \textbf{0.672} & \textbf{0.257} & \textbf{0.327} & \textbf{0.035} & \underline{0.249} & \textbf{0.693} \\
\bottomrule
\end{tabular}}

\end{minipage}\hfill
\begin{minipage}[t]{0.33\textwidth}
\centering
\caption{\textbf{Video motion editing.}
Qual., Text, and Mot.\ denote visual quality, text alignment, and motion plausibility, scored by a VLM from $1$ (worst) to $5$ (best).}
\label{tab:experiments:motionEdit}
\tabcapcompact
\vspace{-0.75em}
\setlength{\tabcolsep}{3pt}
\begin{tabular*}{\linewidth}{@{\extracolsep{\fill}}lccc@{}}
\toprule
Method & Qual.$\uparrow$ & Text$\uparrow$ & Mot.$\uparrow$ \\
\midrule
Edit-by-Track~\cite{2026-editbytrack} & 3.62 & \underline{3.71} & \underline{3.18} \\
Wan-Move~\cite{chu2025wanmove} & 3.48 & 3.52 & 2.94 \\
ATI~\cite{wang2025ati} & 3.39 & 3.65 & 2.87 \\
Go-w-Track~\cite{namekata2026gowiththetrack} & \underline{3.65} & 3.67 & 3.16 \\
\midrule
\method{} (Ours) & \textbf{3.91} & \textbf{3.86} & \textbf{3.32} \\
\bottomrule
\end{tabular*}
\end{minipage}
\tabendcompact
\end{table*}

\begin{table*}[t]
\footnotesize
\begin{minipage}[t]{0.70\textwidth}
\centering
\caption{\textbf{Motion recomposition, multi-reference composition, and long-horizon generation.}
Metrics follow Table~\ref{tab:experiments:motionEdit}, and Scene denotes scene consistency.}
\label{tab:experiments:vlm}
\tabcapcompact
\scriptsize
\setlength{\tabcolsep}{2pt}
\renewcommand{\arraystretch}{0.9}
\begin{tabular*}{\linewidth}{@{\extracolsep{\fill}}l ccc cccc cccc@{}}
\toprule
& \multicolumn{3}{c}{Recomposition} & \multicolumn{4}{c}{Multi-reference} & \multicolumn{4}{c}{Long-horizon} \\
\cmidrule(lr){2-4}\cmidrule(lr){5-8}\cmidrule(l){9-12}
Method & Qual.$\uparrow$ & Text$\uparrow$ & Mot.$\uparrow$ & Qual.$\uparrow$ & Text$\uparrow$ & Mot.$\uparrow$ & Scene$\uparrow$ & Qual.$\uparrow$ & Text$\uparrow$ & Mot.$\uparrow$ & Scene$\uparrow$ \\
\midrule
Seedance~2.0~\cite{bytedance2026seedance2} & \textbf{3.98} & \underline{3.79} & \textbf{3.82} & \textbf{4.08} & \underline{3.74} & \underline{3.41} & \underline{3.63} & \underline{3.86} & 3.42 & \underline{3.55} & \underline{3.07} \\
MiniMax-H3~\cite{minimax2026h3} & 3.84 & 3.77 & 3.60 & \underline{3.97} & 3.68 & 3.29 & 3.48 & 3.71 & \underline{3.49} & 3.48 & 2.91 \\
LynnReal-Omni~\cite{lynnreal2026omni} & 3.71 & 3.65 & 3.56 & 3.82 & 3.66 & 3.17 & 3.39 & 3.58 & 3.38 & 3.44 & 2.83 \\
\midrule
\method{} (Ours) & \underline{3.96} & \textbf{3.88} & \underline{3.79} & 3.91 & \textbf{3.79} & \textbf{3.49} & \textbf{3.89} & \textbf{3.93} & \textbf{3.55} & \textbf{3.67} & \textbf{3.59} \\
\bottomrule
\end{tabular*}
\end{minipage}\hfill
\begin{minipage}[t]{0.28\textwidth}
\centering
    \caption{\textbf{Ablations.}
    Each variant changes one setup of the full model.}
    \label{tab:experiments:training-ablation}
    \tabcapcompact
    \scriptsize
    \setlength{\tabcolsep}{2pt}
    \renewcommand{\arraystretch}{0.9}
    \begin{tabular*}{\linewidth}{@{\extracolsep{\fill}}lccc@{}}
        \toprule
        Variant & EPE$\downarrow$ & PCK@1\%$\uparrow$ & R-LPIPS$\downarrow$ \\
        \midrule
        Full model & \textbf{6.67} & \textbf{0.855} & \textbf{0.150} \\
        \midrule
        Shift $5.0$ & 7.08 & 0.831 & 0.156 \\
        Shift $2.22$ & 7.86 & 0.792 & 0.164 \\
        $c_{\mathrm{R}}=2.0$ & 6.94 & 0.841 & 0.165 \\
        w/o $\mathbf{F}^{\mathrm{xyz}}$ & 8.41 & 0.774 & 0.185 \\
        w/o $\mathbf{F}^{\mathrm{rgb}}$ & 8.97 & 0.758 & 0.178 \\
        \bottomrule
    \end{tabular*}
\end{minipage}
\tabendcompact
\end{table*}

\subsection{Tasks and Setup}
\label{sec:experiments:tasks}
We fine-tune MiniMax-H3 with rank-64 LoRA adapters on about 230k SpatialVID-HQ videos~\cite{wang2025spatialvid} and 100k OpenVidHD videos~\cite{nan2025openvid}.
Training runs for about five days on 32 A100 GPUs, increasing video resolution and length in four stages (Supplement~\ref{supp:worldbend:training}).
We evaluate the final checkpoint on six tasks and compare it with recent task-specific and general video models.
Supplements~\ref{supp:worldbend:tasks} and~\ref{supp:worldbend:eval} give the task inputs and full protocols.
\begin{itemize}
    \item \textbf{Image-to-video motion control.} Animate the first frame of a source video with its camera and object motion.
    We use 37 DAVIS clips~\cite{pont2017davis} and 100 clips from three other datasets~\cite{wang2025spatialvid,zheng2025realcamvid,zhang2026symphomotion}.
    \item \textbf{Video camera retargeting.} Re-render a video along a new camera path.
    We use 20 large viewpoint change paths ($70^\circ$--$360^\circ$) and 77 small viewpoint change paths from Vista4D~\cite{lin2026vista4d} ($5^\circ$--$117^\circ$).
    \item \textbf{Video motion editing.} Change the object motion of a source video, and optionally its camera path.
    We use 13 edits of 9 videos.
    \item \textbf{Motion transfer and recomposition.} Apply motions from reference videos, or poses from reference images, to new characters and scenes.
    We use 10 shot scripts.
    \item \textbf{Multi-reference composition.} Place objects from reference images and videos in a new 4D scene, then set their motion and the camera path.
    We use 11 such cases.
    \item \textbf{Long-horizon video generation.} Generate a $20$-second video, using the 4D scene as explicit 3D memory.
    We use the 10 examples of PROWBench~\cite{prowbench2026}.
\end{itemize}
\vspace{-1.5em}

\paragraph{Metrics.}
Image-to-video motion control and camera retargeting have reference motion.
We therefore measure fidelity to the source video and the errors of the recovered cameras and tracks (Tables~\ref{tab:experiments:i2v} and~\ref{tab:experiments:camretarget}).
The other tasks have no ground-truth video.
Gemini~3.8~Flash~\cite{google2026gemini38flash} scores each of their videos from $1$ to $5$ on visual quality, text alignment, and motion plausibility, and also on scene consistency for multi-reference and long-horizon generation.
We average five ratings per video and two seeds per case.

\subsection{Results}
\label{sec:experiments:results}

\begin{figure*}[t]
    \centering
    \includegraphics[width=\textwidth]{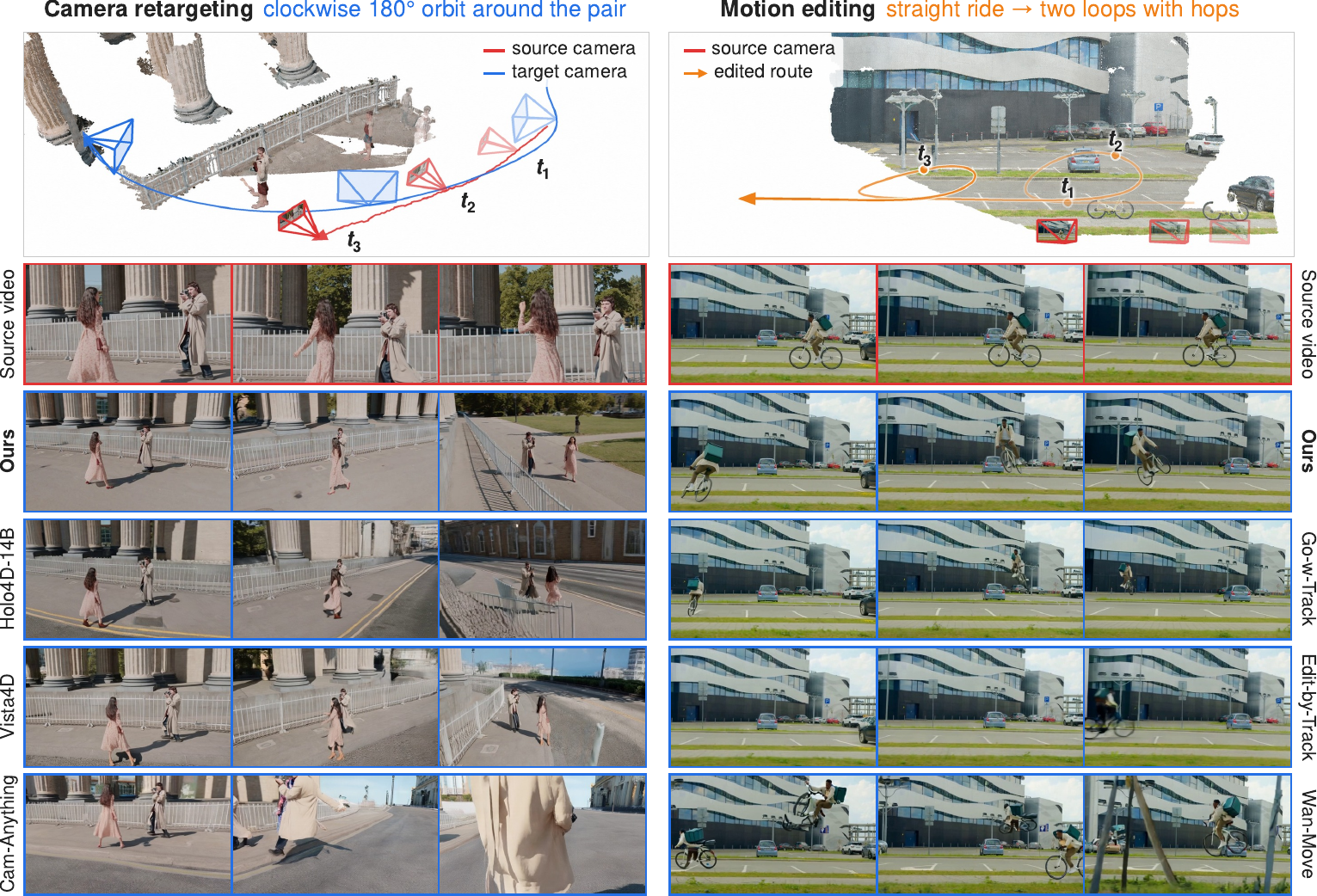}
    \figcapcompact
    \caption{\textbf{Qualitative comparison.}
    \textbf{Left:} camera retargeting with a clockwise $180^\circ$ orbit around the walking pair.
    \textbf{Right:} motion editing that turns a straight ride into two loops with hops.
    The top panels show the authored 4D scenes, with \textcolor{figCamRed}{source cameras} in red, \textcolor{figCamBlue}{target cameras} in blue, and the \textcolor{figRouteOrange}{edited route} in orange.
    Rows show the source video, our result, and the baselines at $t_1$--$t_3$.}
    \label{fig:experiments:qualitative}
    \figendcompact
    \vspace{-0.5em}
\end{figure*}

\begin{figure*}[t]
    \centering
    \includegraphics[width=\textwidth]{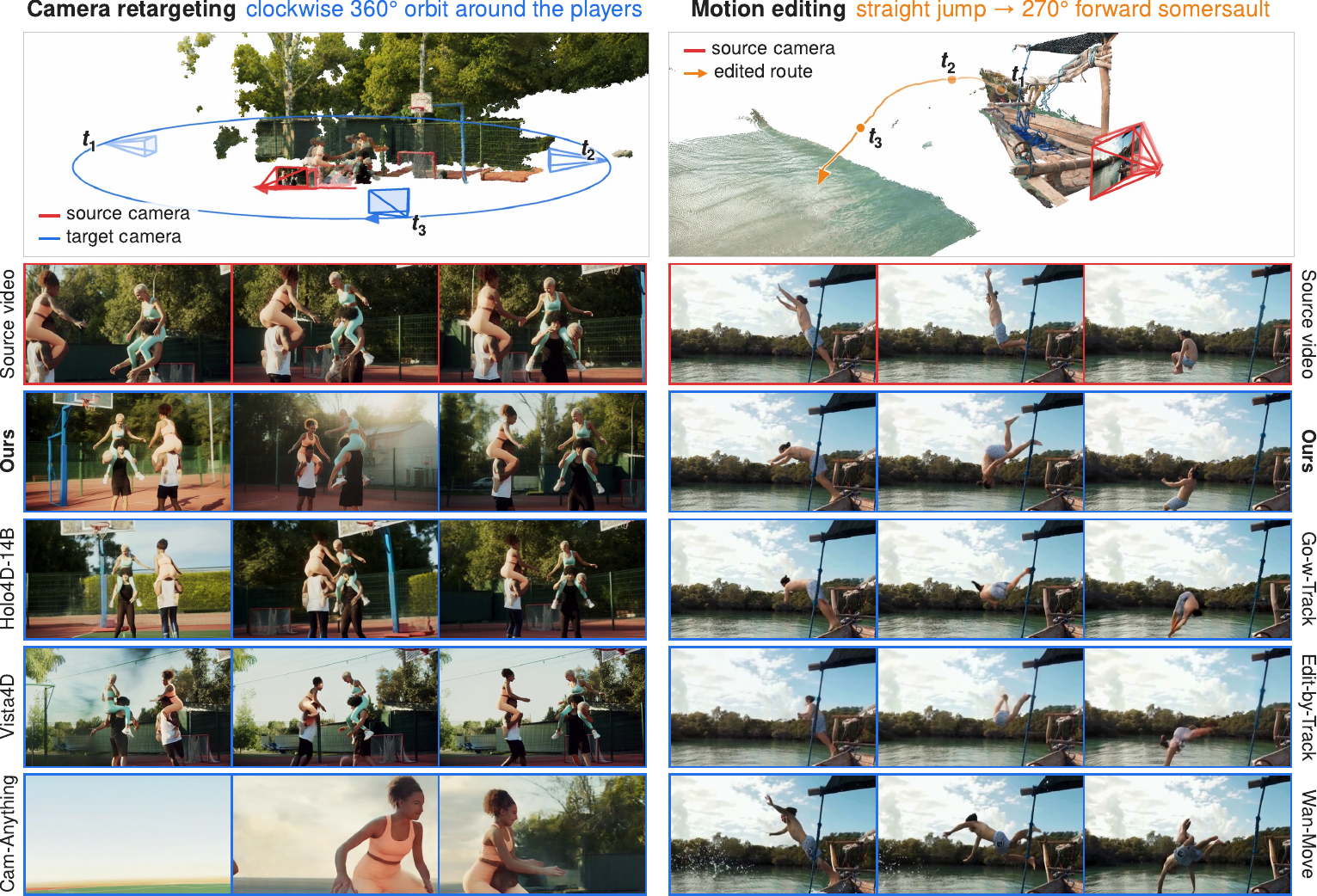}
    \figcapcompact
    \caption{\textbf{Qualitative comparison, continued.}
    \textbf{Left:} camera retargeting with a clockwise $360^\circ$ orbit around the players.
    \textbf{Right:} motion editing that turns a straight jump into a $270^\circ$ forward somersault.
    }
    \label{fig:experiments:qualitative2}
    \figendcompact
    \vspace{-0.5em}
\end{figure*}

\paragraph{Image-to-video motion control.}
\method{} achieves the best fidelity, camera accuracy, and track accuracy (Table~\ref{tab:experiments:i2v}).
For example, it reduces EPE from 7.21 pixels for GenCine, the strongest baseline, to 6.67 pixels.
Our recipe on Wan2.1 already outperforms most baselines, and the stronger prior of MiniMax-H3 improves the results further.
VBench scores of all methods lie within about 2\%, so better control does not reduce perceptual quality.
\vspace{-1em}

\paracompact
\paragraph{Camera retargeting.}
\method{} achieves the lowest camera errors and the best imaging quality in both settings, and its text consistency matches the best baseline (Table~\ref{tab:experiments:camretarget}).
The gain is largest for large viewpoint changes, where RPE-R drops from $2.55^\circ$ for Holo4D-14B to $0.47^\circ$.
The XYZ guidance fixes where each surface appears, so the camera stays on the target path even for wide orbits, including the $360^\circ$ orbit (Figs.~\ref{fig:experiments:qualitative} and~\ref{fig:experiments:qualitative2}, left).

\paracompact
\paragraph{Motion editing and recomposition.}
\method{} achieves the highest scores on all three motion-editing metrics, with the largest gain in visual quality, from 3.65 for Go-w-Track to 3.91 (Table~\ref{tab:experiments:motionEdit}).
In motion recomposition, it achieves the best text alignment, and its visual quality and motion plausibility are within $0.03$ of Seedance~2.0 (Table~\ref{tab:experiments:vlm}).
The right panels of Figs.~\ref{fig:experiments:qualitative} and~\ref{fig:experiments:qualitative2} compare results for two motion editing examples.

\paracompact
\paragraph{Multi-reference and long-horizon generation.}
\method{} achieves the best scores on both tasks, except visual quality in multi-reference composition (Table~\ref{tab:experiments:vlm}).
Its long-horizon scene consistency rises from 3.07 to 3.59, consistent with the explicit 3D state of the 4D scene.

\begin{table}[t]
\centering
\caption{\textbf{User study.}
Preference score $P$ of \method{} against MiniMax-H3 (H3) and Seedance~2.0 (Seed.), with ties counted as half.
Values above $50$ favor \method{}.}
\label{tab:experiments:userStudy}
\tabcapcompact
\scriptsize
\setlength{\tabcolsep}{2pt}
\begin{tabular*}{\linewidth}{@{\extracolsep{\fill}}l cc cc cc cc@{}}
\toprule
& \multicolumn{2}{c}{Multi-reference} & \multicolumn{2}{c}{Recomposition} & \multicolumn{2}{c}{Motion editing} & \multicolumn{2}{c}{All tasks} \\
\cmidrule(lr){2-3}\cmidrule(lr){4-5}\cmidrule(lr){6-7}\cmidrule(l){8-9}
Question & H3 & Seed. & H3 & Seed. & H3 & Seed. & H3 & Seed. \\
\midrule
Intent & 77.1 & 49.1 & 67.4 & 57.6 & 75.9 & 80.0 & 74.0 & 56.3 \\
Fidelity & 75.2 & 48.1 & 62.1 & 57.6 & 75.0 & 80.0 & 71.4 & 55.7 \\
Overall & 78.4 & 51.9 & 63.6 & 58.7 & 75.9 & 81.7 & 73.6 & 58.5 \\
\bottomrule
\end{tabular*}
\tabendcompact
\end{table}

\paracompact
\paragraph{User study.}
VLM scores may not fully reflect human judgment, so we also run a blind A/B study on multi-reference composition, motion transfer and recomposition, and video motion editing.
Each comparison pairs \method{} with Seedance~2.0 or MiniMax-H3, which receive the blockout videos, or in motion editing the source video with a prompt that describes the edit.
Twenty participants answer three questions per comparison with A, B, or tie: whether the motion and camera follow the intent (Intent), whether the content matches the references or the source video (Fidelity), and which video is better overall (Overall).
Table~\ref{tab:experiments:userStudy} reports the preference score $P$, the percentage of answers that favor \method{}.
Against MiniMax-H3, it scores $73.6$ and is preferred on all three tasks.
Against Seedance~2.0, it scores $58.5$ and is preferred in motion editing ($81.7$) and motion transfer and recomposition ($58.7$).
Supplement~\ref{supp:worldbend:userStudy} gives the interface, participants, and score definition.

\subsection{Ablation Studies}
\label{sec:experiments:ablation}

We ablate the motion representation and the training strategy, and measure training efficiency.
Supplement~\ref{supp:worldbend:cost} reports inference time and agent cost.

\begin{figure}[t]
    \centering
    \includegraphics[width=0.9\columnwidth]{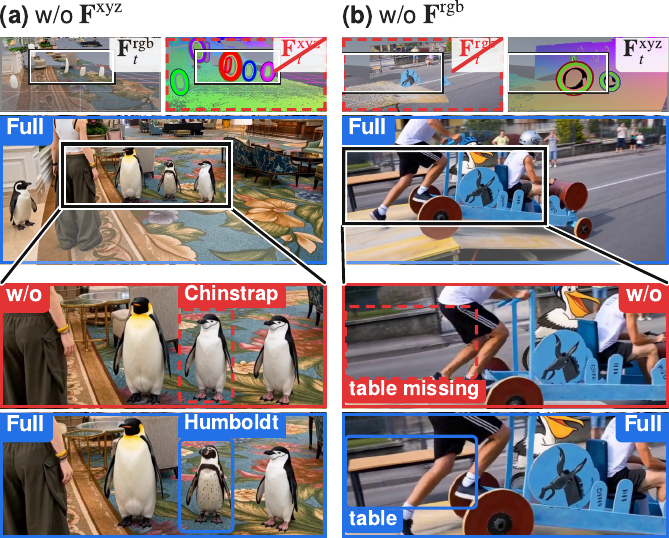}
    \figcapcompact
    \caption{\textbf{Representation ablation.}
    Each column shows, from top to bottom, the guidance frames $\mathbf{F}^{\mathrm{rgb}}_t$ and $\mathbf{F}^{\mathrm{xyz}}_t$, the result of the full representation, and zoomed views of the boxed regions.
    \textbf{(a)} Without XYZ, the Humboldt penguin becomes a second Chinstrap penguin.
    \textbf{(b)} Without RGB, the table is missing.}
    \label{fig:experiments:representationAblation}
    \figendcompact
\end{figure}

\paracompact
\paragraph{Motion representation.}
We remove either the XYZ conditions $\mathbf{F}^{\mathrm{xyz}}$ or the RGB conditions $\mathbf{F}^{\mathrm{rgb}}$.
Table~\ref{tab:experiments:training-ablation} reports EPE, PCK@1\%, and R-LPIPS, and Fig.~\ref{fig:experiments:representationAblation} shows two examples.
Without XYZ, the model must match handles to references by appearance alone.
In Fig.~\ref{fig:experiments:representationAblation}(a), the penguins look like similar white blobs in $\mathbf{F}^{\mathrm{rgb}}_t$.
The model binds the wrong reference and renders the Humboldt penguin as a second Chinstrap penguin.
With the full representation, the handle rings in $\mathbf{F}^{\mathrm{xyz}}_t$ link each handle to its reference, and each penguin keeps its identity.
Without RGB, the model must locate objects from geometry alone, which fails for thin or sparsely sampled objects.
In Fig.~\ref{fig:experiments:representationAblation}(b), the table covers few pixels in $\mathbf{F}^{\mathrm{xyz}}_t$, and its XYZ colors are close to those of the street behind it.
The model omits the table, whereas the full model generates it at the authored location.

\begin{figure}[t]
    \centering
    \includegraphics[width=\columnwidth]{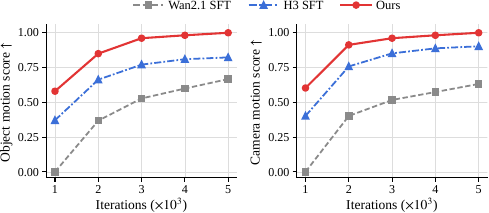}
    \figcapcompact
    \caption{\textbf{Performance with training iterations.}
    \textbf{Left:} object motion score for image-to-video motion control (mean of normalized PCK@1\%, R-LPIPS, and camera metrics).
    \textbf{Right:} camera motion score for camera retargeting (mean of normalized RPE-T and RPE-R).
    Metrics are min--max normalized over all checkpoints. Error metrics are reversed so that higher is better.}
    \label{fig:experiments:trainingEfficiency}
    \figendcompact
\end{figure}

\paracompact
\paragraph{Training strategy.}
The full model uses shift $10$ and $c_{\mathrm{S}}=4.5$, $c_{\mathrm{R}}=4.0$ (Eq.~\eqref{eq:worldbend:training-cfg}).
Table~\ref{tab:experiments:training-ablation} varies one setting for image-to-video motion control.
Lower shifts ($5.0$ or $2.22$) reduce high-noise training; $c_{\mathrm{R}}=2.0$ weakens reference guidance.
All three variants worsen model performance.
Supplement~\ref{supp:worldbend:trainingAblation} gives the training budget and evaluation details.

\paracompact
\paragraph{Switch ratio.}
The best switch ratio $k/N$ depends on the task.
It is $0.4$--$0.5$ with real source videos and dense controls, and $0.3$ with sparser controls (Supplement~\ref{supp:worldbend:switch}).

\paracompact
\paragraph{Training efficiency.}
Fig.~\ref{fig:experiments:trainingEfficiency} compares three training settings.
\emph{Wan2.1 SFT} fine-tunes Wan2.1 on the same data with a similar motion representation.
\emph{H3 SFT} uses standard timestep sampling and the adapted H3 model for all inference steps.
\method{} combines high-noise training with two-stage inference.
\method{} scores highest at every checkpoint and nears its final scores after about $5{,}000$ iterations.
The adapters only need to learn layout and motion, while the pretrained model refines appearance.

\section{Conclusion}
\label{sec:conclusion}
We presented \method{}, a single video model for 4D composition.
Paired RGB and XYZ inputs make the correspondence between
reference appearance and authored motion explicit.
Cross-time reprojection lets the model learn to follow them from
monocular videos alone, without authored guidance or paired editing data.
An LLM agent aids scene construction and the authoring of
camera and object motion.
A single checkpoint performs six tasks and outperforms specialized
methods on camera retargeting and motion editing.
However, our approach is sensitive to the quality of the reconstructed
geometry and to the completion ability of the generator.

\ifdefined\WorldBindReview\else
\section*{Acknowledgements}
We thank our colleagues at Adobe and Johns Hopkins University for their support and feedback throughout this project.
We thank Sihui Ji, Xiaoyan Cong, and Guofeng Zhang for their helpful suggestions and discussions during the early stages of this work.
We also thank Trong-Tung Nguyen for helpful discussions and suggestions on the results and demo video.

\fi
\section*{LLM Usage Statement}

We used LLMs and other generative AI tools in the research and in the writing, as described below.
The authors reviewed all outputs and take full responsibility for the content of this paper.

\paragraph{Method and experiments.}
In our authoring workflow (Sec.~\ref{sec:method:inference}), an agent driven by GPT-6 Astra edits scenes in Blender from natural-language instructions.
The same agent authors the edited motions and writes the shot scripts and generation prompts of the evaluation cases (Supplements~\ref{supp:worldbend:tasks:motionEdit}--\ref{supp:worldbend:tasks:longHorizon}).
Qwen3.8-Flash-Next generates the text captions of the training videos.
Gemini~3.8~Flash~\cite{google2026gemini38flash} scores the generated videos in the VLM-based evaluation (Sec.~\ref{sec:experiments:tasks}).

\paragraph{Code.}
OpenAI Codex, Claude Code, and GitHub Copilot CLI assisted in writing code for data processing, training, evaluation, and figure plotting.
The authors checked this code and the resulting numbers.

\paragraph{Writing.}
GitHub Copilot CLI helped polish the text of the paper and the supplement, including grammar, wording, and \LaTeX{} formatting.
All technical content and reported numbers come from our experiments and were checked by the authors.
No LLM was used for research ideation or literature search.

{
    \small
    \bibliographystyle{ieeenat_fullname}
    \bibliography{main}
}

\clearpage
\setcounter{page}{1}
\renewcommand{\thepage}{S\arabic{page}}
\maketitlesupplementary
\appendix
\setcounter{figure}{0}
\setcounter{table}{0}
\renewcommand{\thefigure}{S\arabic{figure}}
\renewcommand{\thetable}{S\arabic{table}}
\setcounter{equation}{0}
\renewcommand{\theequation}{S\arabic{equation}}
\renewcommand{\theHequation}{supp.\arabic{equation}}

\section*{Overview}
\label{supp:worldbend:overview}
This supplement covers the following topics.
\begin{itemize}[leftmargin=1em,labelsep=0.4em,itemsep=5pt,parsep=0pt,topsep=4pt]
    \item \textbf{Sec.~\ref{supp:worldbend:attention}: Attention analysis.}
    Full frames and zoom views for the analysis in Fig.~\ref{fig:teaser_attention}.
    \item \textbf{Sec.~\ref{supp:worldbend:representationDetails}: Representation.}
    \begin{itemize}[leftmargin=1em,topsep=2pt,itemsep=0pt,parsep=0pt]
        \item 4D scene reconstruction (Sec.~\ref{supp:worldbend:reconstruction}).
        \item Paired RGB/XYZ rendering (Sec.~\ref{supp:worldbend:representation}).
        \item XYZ coordinate normalization (Sec.~\ref{supp:worldbend:encoding}).
    \end{itemize}
    \item \textbf{Sec.~\ref{supp:worldbend:trainingDetails}: Training.}
    \begin{itemize}[leftmargin=1em,topsep=2pt,itemsep=0pt,parsep=0pt]
        \item Cross-time reprojection and augmentation (Sec.~\ref{supp:worldbend:masking}).
        \item Reference image augmentation (Sec.~\ref{supp:worldbend:reference-augmentation}).
        \item H3 positional encoding (Sec.~\ref{supp:worldbend:positions}).
        \item Training configuration (Sec.~\ref{supp:worldbend:training}).
    \end{itemize}
    \item \textbf{Sec.~\ref{supp:worldbend:tasks}: Inference.}
    Input construction for all six 4D composition tasks.
    \item \textbf{Sec.~\ref{supp:worldbend:eval}: Evaluation protocols.}
    Protocols for all six tasks.
    \item \textbf{Sec.~\ref{supp:worldbend:userStudy}: User study.}
    Interface, questions, and participants.
    \item \textbf{Sec.~\ref{supp:worldbend:analysis}: Ablations and analysis.}
    \begin{itemize}[leftmargin=1em,topsep=2pt,itemsep=0pt,parsep=0pt]
        \item Ablation details (Sec.~\ref{supp:worldbend:trainingAblation}).
        \item Two-stage inference switch ratio (Sec.~\ref{supp:worldbend:switch}).
        \item Inference time and agent cost (Sec.~\ref{supp:worldbend:cost}).
        \item Reference binding accuracy (Sec.~\ref{supp:worldbend:binding}).
    \end{itemize}
    \item \textbf{Sec.~\ref{supp:worldbend:vlmPrompts}: VLM evaluation prompts.}
    Prompt templates and scoring rubrics.
    \item \textbf{Sec.~\ref{supp:worldbend:impact}: Societal impact.}
    Potential uses and misuse of the method.
\end{itemize}

\medskip
\noindent\emph{Notation.}
All resolutions are given as height${\times}$width.

\section{Attention Analysis with a Blockout Video}
\label{supp:worldbend:attention}

\begin{figure*}[t]
    \centering
    \includegraphics[width=\textwidth]{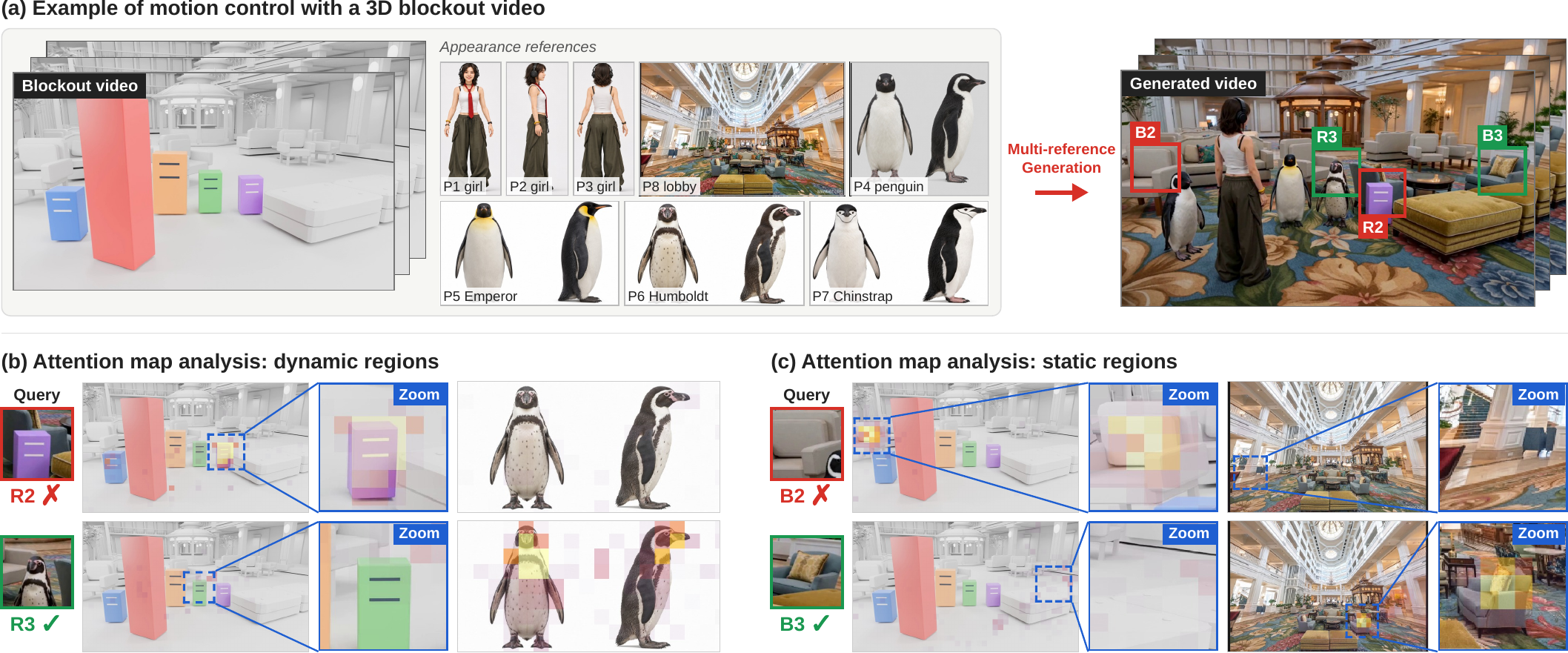}
    \caption{\textbf{Full attention analysis for Fig.~\ref{fig:teaser_attention}.}
    \textbf{(a)}~MiniMax-H3 receives a 3D blockout video for camera and object motion, and appearance references.
    Only the prompt links each blockout box to its reference.
    The first generated frame shows two dynamic (R) and two static (B) query regions.
    \textbf{(b, c)}~Attention from each query (left) to blockout frame~0 (middle) and to its reference (right, P6 in \textbf{(b)} and P8 in \textbf{(c)}), averaged over the 56 heads of DiT block~49.
    All heatmaps share one scale (purple to yellow: low to high), and dashed boxes mark the zoomed regions.
    Regions that attend to their reference are rendered correctly (\figbadge{attnOk}{R3}, \figbadge{attnOk}{B3}).
    Regions that attend mainly to the blockout video are wrong (\figbadge{attnBad}{R2}, \figbadge{attnBad}{B2}).}
    \label{fig:supp:attention_full}
\end{figure*}

Fig.~\ref{fig:supp:attention_full} expands Fig.~\ref{fig:teaser_attention} with full frames and zoom views.

\section{Representation Details}
\label{supp:worldbend:representationDetails}

This section details how we reconstruct the 4D scene, render the paired RGB and XYZ maps from it, and encode world coordinates as colors.

\subsection{4D Scene Reconstruction}
\label{supp:worldbend:reconstruction}

This subsection expands the 4D scene reconstruction in Sec.~\ref{sec:method:data}.
It provides the static points and the 3D point tracks, from which we build the motion handles.
Secs.~\ref{supp:worldbend:representation} and~\ref{supp:worldbend:masking} use both to render the inputs.

\paragraph{Notation.}
We first recall the notation of the main paper, which we use in this and the following sections.
The source video is $\{\mathbf{x}_s\}_{s=0}^{G-1}$, and the target video $\{\mathbf{x}_{a+t}\}_{t=0}^{T-1}$ is a part of it.
We index source frames by $s$ and target frames by $t$.
Frame $t$ has intrinsics $\mathbf{K}_t$ and world-to-camera pose $(\mathbf{R}_t,\mathbf{t}_t)$, and $\mathbf{u}_t(\mathbf{p})$ is the pixel of world point $\mathbf{p}$ in this frame (Eq.~\eqref{eq:worldbend:projection}).
Source frames use the same symbols with index $s$.
For a target-frame index $t$, the camera and geometry are those of source frame $a+t$.
$\mathbf{x}_s(\mathbf{u})$ is the observed color of source frame $s$ at pixel $\mathbf{u}$.
$\mathcal{N}(\mathbf{p})$ encodes a world point as an XYZ color and is shared by all inputs of a sample (Sec.~\ref{supp:worldbend:encoding}).
Motion handle $i$ is born at frame $b_i$.
At frame $t$, its support is $\mathcal{H}_{t,i}=\{\mathbf{p}_{t,j}\mid j\in\mathcal{I}_{t,i}\}$, where $\mathcal{I}_{t,i}$ indexes the tracked points of the handle available at $t$ and $\mathbf{p}_{t,j}$ is the world position of point $j$, obtained by Eq.~\eqref{eq:worldbend:backprojection}.

\paragraph{Lifting to world space.}
We run the 2D tracker from several query frames at a fixed frame interval, so the tracks cover the whole source video.
Let $\mathbf{u}_{s,j}$ be the 2D position of tracked point $j$ in frame $s$.
Inverting Eq.~\eqref{eq:worldbend:projection} gives its world position
\begin{equation}
    \mathbf{p}_{s,j}
    = \mathbf{R}_s^\top\!\left[
        \mathbf{D}_s(\mathbf{u}_{s,j})
        \mathbf{K}_s^{-1}\tilde{\mathbf{u}}_{s,j}
        -\mathbf{t}_s
    \right],
    \label{eq:worldbend:backprojection}
\end{equation}
where $\tilde{\mathbf{u}}_{s,j}=(u_{s,j},v_{s,j},1)^\top$ and $\mathbf{D}_s$ is the depth map of frame $s$.
The same operation lifts valid static pixels.
All geometry is expressed in the same world coordinate system, which is relative to the first camera of the source video.

\paragraph{Implementation details.}
Table~\ref{tab:supp:anno4d} lists the settings of the annotation pipeline for the training videos.
We resample each video to $16$\,FPS, keep at most its first $300$ frames, and skip videos with fewer than $49$ frames.
ViPE~\cite{vipe} estimates the camera poses and intrinsics, and Depth Anything 3~\cite{dav3} predicts the final depth over overlapping windows of the clip.
CoWTracker~\cite{cowtracker} tracks points seeded on a regular pixel grid from query frames placed every $16$ frames.
A point counts as visible when the product of its predicted visibility and confidence exceeds $0.1$.
All annotations are stored at $480{\times}832$.
For the higher-resolution training stages (Sec.~\ref{supp:worldbend:training}), we re-read only the target frames from the original high-resolution videos.
The references and guidance videos are still rendered from the $480{\times}832$ annotation.

\begin{table}[t]
\centering
\caption{\textbf{4D annotation settings.}
Settings of the 4D reconstruction used for the training videos.}
\label{tab:supp:anno4d}
\footnotesize
\setlength{\tabcolsep}{2pt}
\begin{tabular}{@{}ll@{}}
\toprule
Setting & Value \\
\midrule
\multicolumn{2}{@{}l}{\emph{Clips}} \\
Frame rate & $16$\,FPS \\
Frames per clip & $49$--$300$, from the video start \\
Annotation resolution & $480{\times}832$ \\
RGB resolution & $480{\times}832$, $640{\times}1120$, $768{\times}1344$\\
\midrule
\multicolumn{2}{@{}l}{\emph{Camera and depth}} \\
Camera poses, intrinsics & ViPE~\cite{vipe} v1.2.0 (SLAM) \\
Depth model & Depth Anything 3, DA3-Giant~\cite{dav3} \\
Depth windows & $120$ frames, $60$-frame overlap \\
\midrule
\multicolumn{2}{@{}l}{\emph{Masks and tracks}} \\
Object masks & SAM2~\cite{sam2} from ViPE\\
Point tracker & CoWTracker~\cite{cowtracker} \\
Query frames & every $16$ frames from frame $0$ \\
Seed grid & every $2$nd pixel \\
\midrule
\multicolumn{2}{@{}l}{\emph{Data}} \\
Annotated clips & SpatialVID-HQ $336$k, OpenVidHD $433$k  \\
Clips used for training & SpatialVID-HQ ${\sim}230$k, OpenVidHD ${\sim}100$k \\
\bottomrule
\end{tabular}
\end{table}

\subsection{Rendering of the Paired RGB and XYZ Maps}
\label{supp:worldbend:representation}

This subsection details how we render the guidance videos $\mathbf{F}^{\mathrm{rgb}}$ and $\mathbf{F}^{\mathrm{xyz}}$ and the reference pair $(\mathbf{I}^{\mathrm{rgb}}_r,\mathbf{I}^{\mathrm{xyz}}_r)$ of Sec.~\ref{sec:method:representation}.
We use the notation of Sec.~\ref{supp:worldbend:reconstruction}.
Each handle is drawn as a \emph{center}, which shows its current geometry, and a surrounding \emph{ring}, which shows its geometry at the birth frame.
Two boundary lines enclose the ring.

\paragraph{Static background.}
We lift the depth of the selected source frames into a static point cloud $\mathcal{P}$, and each point keeps its observed color.
Points inside a padded box around each dynamic object are excluded.
At target frame $t$, we project $\mathcal{P}$ and keep the nearest point at each pixel.
These points give the world coordinates in $\mathbf{F}^{\mathrm{xyz}}_t$ and the observed colors in $\mathbf{F}^{\mathrm{rgb}}_t$.
To fill small holes in $\mathbf{F}^{\mathrm{xyz}}_t$, we fit local Gaussians to nearby surface points and evaluate them along camera rays to estimate the missing surface points.
The filled pixels get no RGB value, since their appearance was never observed.

\paragraph{Handle centers.}
Each tracked point $j$ keeps its color at the birth frame, $\mathbf{c}_j=\mathbf{x}_{b_i}\bigl(\mathbf{u}_{b_i}(\mathbf{p}_{b_i,j})\bigr)$.
At frame $t$, we fit a 3D Gaussian $\mathcal{G}_{t,i}$ to the support $\mathcal{H}_{t,i}$ from its mean and covariance.
Projecting $\mathcal{G}_{t,i}$ into frame $t$ gives the \emph{footprint} $\Omega_{t,i}$, the image region covered by the handle.
For each footprint pixel, we evaluate local Gaussians fitted to the tracked points along the camera ray to find the current surface point $\hat{\mathbf{p}}^{\mathrm{cur}}_t(\mathbf{u})$.
The pixels where a surface point is found form the center $\mathcal{C}_{t,i}\subseteq\Omega_{t,i}$.
In $\mathbf{F}^{\mathrm{xyz}}_t$, the center stores the current coordinates $\mathcal{N}(\hat{\mathbf{p}}^{\mathrm{cur}}_t(\mathbf{u}))$, which describe the motion of the handle.
In $\mathbf{F}^{\mathrm{rgb}}_t$, the center stores the colors $\mathbf{c}_j$, drawn at the current pixels $\mathbf{u}_t(\mathbf{p}_{t,j})$.
Footprint pixels outside the center stay empty.

\paragraph{Handle rings.}
The ring stores the coordinates of the handle at its birth frame $b_i$.
These coordinates do not change over time, so the ring colors identify the handle in every frame and in every input.
We form the ring $\mathcal{R}_{t,i}$ by dilating the footprint $\Omega_{t,i}$ and removing the footprint itself.
Its width grows with the footprint size, within a minimum and a maximum width.
The ring colors come from the birth-frame Gaussian $\mathcal{G}_{b_i,i}$, which stays fixed.
To find the birth-frame point shown by a ring pixel, we fit an affine map $\mathbf{A}_{t,i}\in\mathbb{R}^{2\times3}$ from pixels of frame $t$ to pixels of frame $b_i$, using the tracked points as pairs.
For a pixel $\mathbf{u}=(u,v)^\top$, its homogeneous form is $\tilde{\mathbf{u}}=(u,v,1)^\top$, so $\mathbf{A}_{t,i}\tilde{\mathbf{u}}$ is a pixel of frame $b_i$.
Similarly, $\tilde{\mathbf{u}}_t(\mathbf{p})$ is the homogeneous form of $\mathbf{u}_t(\mathbf{p})$.
Let $\rho_{b_i}(\mathbf{u};\mathcal{G})$ return the point of highest density of the Gaussian $\mathcal{G}$ along the camera ray of frame $b_i$ through pixel $\mathbf{u}$.
The affine map and the birth-frame coordinate of a ring pixel $\mathbf{u}\in\mathcal{R}_{t,i}$ are
\begin{equation}
    \begin{gathered}
        \mathbf{A}_{t,i}
        = \operatorname*{arg\,min}_{\mathbf{A}}
        \sum_{j\in\mathcal{I}_{t,i}}\!\bigl\lVert
        \mathbf{A}\tilde{\mathbf{u}}_t(\mathbf{p}_{t,j})
        -\mathbf{u}_{b_i}(\mathbf{p}_{b_i,j})\bigr\rVert^2,\\
        \hat{\mathbf{p}}^{\mathrm{src}}_{t,i}(\mathbf{u})
        = \rho_{b_i}\!\bigl(\mathbf{A}_{t,i}\tilde{\mathbf{u}};\,
        \mathcal{G}_{b_i,i}\bigr).
    \end{gathered}
    \label{eq:worldbend:identity}
\end{equation}
The first line fits the affine map by least squares over the tracked points.
The second line maps $\mathbf{u}$ to frame $b_i$ and lifts it onto the birth-frame Gaussian.
When the handle points have no tracked correspondences, we instead fit the affine map that aligns the projected means and covariances of $\mathcal{G}_{t,i}$ and $\mathcal{G}_{b_i,i}$.
In both cases, the current geometry decides where the ring is drawn, and the birth-frame coordinates decide its colors.
As the handle moves, the ring moves with it and keeps its color pattern.
The ring position thus shows the translation of the handle, and the turning of the pattern shows its orientation change.

\paragraph{Boundaries and overlaps.}
Two boundary lines enclose each ring.
They use a lighter and a darker shade of one hue, which is fixed for each handle and distinct across handles.
These colors help identify the handle and do not encode coordinates.
When handles overlap, we draw them from far to near by the depth of their centers.
A nearer handle thus covers the center, ring, and boundaries of a farther one.

\paragraph{XYZ guidance frame.}
Let $\mathcal{E}_{t,i}\subseteq\mathcal{R}_{t,i}$ be the boundary pixels of handle $i$ and $\boldsymbol{\beta}_i$ their colors.
Let $\mathbf{p}^{\star}_t(\mathbf{u})$ be the visible static point at pixel $\mathbf{u}$, including hole-filled points.
The viewport $\mathbf{v}_t(\mathbf{u})$ is a synthetic background with a ground grid, which gives camera-motion cues where there is no geometry.
For pixel $\mathbf{u}$, let $i$ be the handle that owns it after depth ordering.
Taking the first case that applies, the XYZ guidance frame is
\begin{equation}
    \mathbf{F}^{\mathrm{xyz}}_t(\mathbf{u}) =
    \begin{cases}
        \mathcal{N}\bigl(\hat{\mathbf{p}}^{\mathrm{cur}}_t(\mathbf{u})\bigr), & \mathbf{u}\in\mathcal{C}_{t,i}\ \text{(center)},\\
        \boldsymbol{\beta}_i(\mathbf{u}), & \mathbf{u}\in\mathcal{E}_{t,i}\ \text{(boundary)},\\
        \mathcal{N}\bigl(\hat{\mathbf{p}}^{\mathrm{src}}_{t,i}(\mathbf{u})\bigr), & \mathbf{u}\in\mathcal{R}_{t,i}\ \text{(ring)},\\
        \mathbf{0}, & \mathbf{u}\in\Omega_{t,i}\ \text{(empty footprint)},\\
        \mathcal{N}\bigl(\mathbf{p}^{\star}_t(\mathbf{u})\bigr), & \text{static geometry},\\
        \mathbf{v}_t(\mathbf{u}), & \text{otherwise (viewport)}.
    \end{cases}
    \label{eq:worldbend:xyz-map}
\end{equation}
From top to bottom, a pixel shows the current coordinate of a handle center, a boundary color, the birth-frame coordinate of a ring, black for the empty part of a footprint, the coordinate of static geometry, or the viewport.

\paragraph{RGB guidance frame.}
$\mathbf{F}^{\mathrm{rgb}}_t$ contains only observed colors, on handle centers and static geometry, over an RGB viewport.
Rings and boundaries appear only in $\mathbf{F}^{\mathrm{xyz}}_t$, since they encode coordinates and handle identity rather than appearance.

\paragraph{Reference pairs.}
Each reference pair $(\mathbf{I}^{\mathrm{rgb}}_r,\mathbf{I}^{\mathrm{xyz}}_r)$ is built from one source frame $\mathbf{x}_{s_r}$.
$\mathbf{I}^{\mathrm{rgb}}_r$ is a crop of the observed frame.
$\mathbf{I}^{\mathrm{xyz}}_r$ encodes the world coordinates computed from the depth of the same frame.
Each handle visible in that frame is drawn on top with the same center, ring, and boundaries as in $\mathbf{F}^{\mathrm{xyz}}_t$.
A handle thus has the same ring and boundary colors in the guidance video and in the references.
Both images use the same crop, so they stay pixel-aligned.

\paragraph{View-angle filtering.}
Rendering can optionally discard points that the target camera sees from behind or at grazing angles.
We estimate the normal of each point in the source frame that provides its depth.
We take up to $16$ nearest neighbors of the point in the source image and fit a 3D Gaussian to their world positions.
The normal $\mathbf{n}(\mathbf{p})$ is the eigenvector of the smallest eigenvalue of its covariance.
We orient it away from the source camera, along the source viewing direction.
The normal is marked unreliable when the neighbors do not form a smooth surface patch, for example at depth edges.
Let $\mathbf{o}^{\mathrm{cam}}_t=-\mathbf{R}_t^\top\mathbf{t}_t$ be the camera center of target frame $t$.
A point is kept only if its normal is reliable and
\begin{equation}
    \mathbf{n}(\mathbf{p})^\top
    \frac{\mathbf{p}-\mathbf{o}^{\mathrm{cam}}_t}
         {\|\mathbf{p}-\mathbf{o}^{\mathrm{cam}}_t\|_2}
    \geq \cos\theta_{\max},
    \label{eq:worldbend:view-angle}
\end{equation}
where $0\leq\theta_{\max}\leq\pi/2$ is the largest allowed angle between the normal and the viewing direction.
Since the normal points away from the source camera, the left side is positive only when the target camera sees the same side of the surface as the source camera.
The filter thus removes the unobserved back side of surfaces, and a smaller $\theta_{\max}$ also removes unreliable samples at grazing angles.

\subsection{XYZ Coordinate Normalization}
\label{supp:worldbend:encoding}

We use two shared normalization stages to encode scene coordinates as colors.
First, we estimate a clip-wide center $\mathbf{o}$ and per-axis half-range $\boldsymbol{\sigma}$ from valid geometry, excluding outliers from these statistics.
After reference cropping and guidance composition (Sec.~\ref{supp:worldbend:masking}), we fit a second center $\widetilde{\mathbf{o}}$ and half-range $\widetilde{\boldsymbol{\sigma}}$ to the first-stage normalized coordinates $\mathbf{q}(\mathbf{p})$ of all rendered scene points in the sample.
This fit excludes boundary colors, the synthetic viewport, empty footprint pixels, and padding.
The resulting color encoding is
\begin{equation}
    \begin{aligned}
        \mathbf{q}(\mathbf{p})
        &= \operatorname{clip}\!\left(
            \frac{\mathbf{p}-\mathbf{o}}{\boldsymbol{\sigma}},-1,1
        \right),\\
        \mathcal{N}(\mathbf{p})
        &= \frac{1}{2}\left[
            \frac{\mathbf{q}(\mathbf{p})-\widetilde{\mathbf{o}}}
                 {\widetilde{\boldsymbol{\sigma}}}
            +\mathbf{1}
        \right],
    \end{aligned}
    \label{eq:worldbend:encoding}
\end{equation}
where division and clipping operate independently on each coordinate and $\mathbf{1}=(1,1,1)^\top$.
The second stage uses a minimum half-range to avoid amplifying nearly constant coordinates.
Both stages are shared across all reference and guidance XYZ maps of the sample.
Thus, the same coordinate receives the same color across these inputs.

\section{Training Details}
\label{supp:worldbend:trainingDetails}

This section details how we build the training samples from monocular videos and how we train the model.

\subsection{Cross-Time Reprojection and Augmentation}
\label{supp:worldbend:masking}

This subsection expands the cross-time reprojection and partial exposure of Sec.~\ref{sec:method:data}.

\begin{figure*}[t]
    \centering
    \begin{minipage}[b]{0.415\textwidth}
        \centering
        \includegraphics[width=\linewidth]{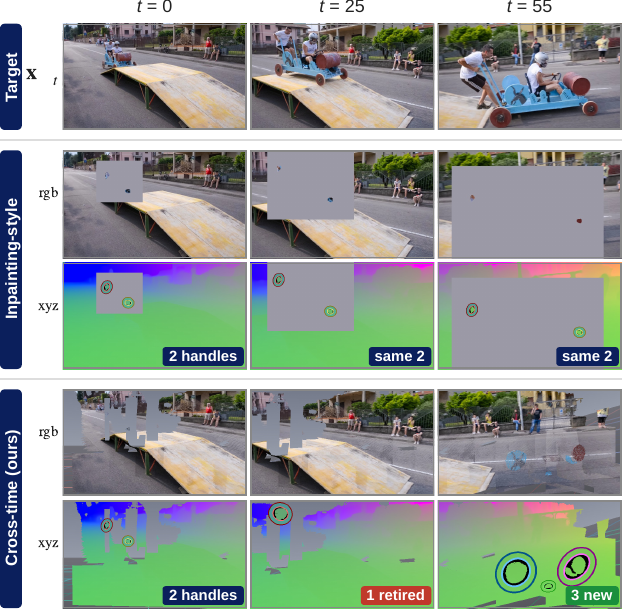}\\[2pt]
        \small (a) Training inputs over time
    \end{minipage}\hfill
    \begin{minipage}[b]{0.558\textwidth}
        \centering
        \includegraphics[width=\linewidth]{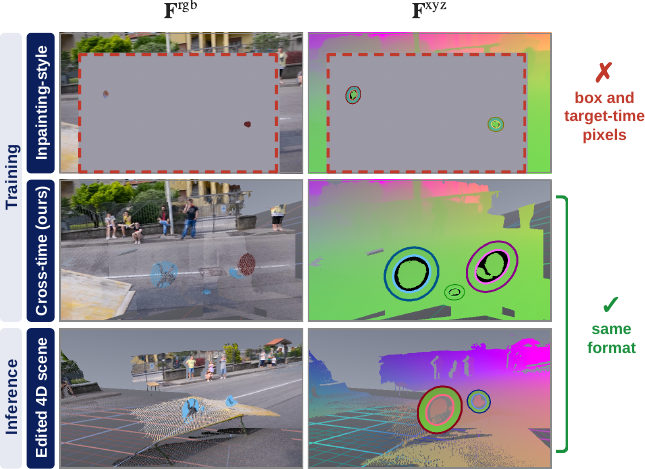}\\[2pt]
        \small (b) Training vs.\ inference guidance
    \end{minipage}
    \caption{\textbf{Inpainting-style masking vs.\ cross-time reprojection.}
    \textbf{(a)}~Below the target frames, inpainting-style masking hides a box around the moving objects, and all other pixels come from the same time step.
    Cross-time reprojection fills the background from other frames and draws the motion handles on top.
    \textbf{(b)}~Guidance frames $\mathbf{F}^{\mathrm{rgb}}$ and $\mathbf{F}^{\mathrm{xyz}}$ of the same clip.
    Inpainting-style masking keeps the target-frame pixels outside a box (dashed), which never appear at inference.
    Cross-time reprojection has the same format as the inference guidance, rendered here from an edited 4D scene.}
    \label{fig:4d_masking}
\end{figure*}

\paragraph{Cross-time reprojection vs.\ inpainting-style masking.}
A common way to build self-supervised inputs is inpainting-style masking, which hides part of each target frame and keeps the rest (Fig.~\ref{fig:4d_masking}a, middle rows).
This has two problems.
First, the kept pixels come from the same time step as the target, so the model can copy them instead of learning correspondence.
Second, the mask itself leaks information.
The hidden box marks where the moving objects are.
No such box exists at inference, where the guidance is rendered from a 4D scene rather than cut out of the target video (Fig.~\ref{fig:4d_masking}b).
Cross-time reprojection avoids both problems (Fig.~\ref{fig:4d_masking}a, bottom rows).
It fills the background from other frames and draws the motion handles with the colors of their birth frames.
The guidance colors thus usually come from other times than the target frame, and the training inputs are rendered in the same way as the inputs at inference.

\paragraph{Reference frame sampling.}
We first rank the candidate frames by how many objects named in the text prompt they show and by how far apart they are in time.
Any two selected candidates are at least a minimum time gap apart.
The first valid crop from the highest-ranked frame starts the reference set.
For each later proposal, we sample a source frame $s$ with probability
\begin{equation}
    \begin{aligned}
        q_s &= \alpha\hat{k}_s+(1-\alpha)\hat{c}_s,\\
        \Pr(s) &\propto (1+q_s)(1+\omega_s)(1+\lambda \delta_s).
    \end{aligned}
    \label{eq:worldbend:reference-sampling}
\end{equation}
Here, $\hat{k}_s$ and $\hat{c}_s$ are the normalized counts of visible motion handles and prompt-matched objects in frame $s$, and the content score $q_s$ mixes them with weight $\alpha$.
The coverage term $\omega_s$ is the fraction of frame $s$ not yet covered by accepted crops.
The gap term $\delta_s$ is the smallest time gap to an accepted reference source, divided by the time span of the candidate pool.
We set $\delta_s=0$ when this span is zero, and $\lambda$ sets its weight.
We update $\Pr(s)$ after each accepted crop.
This favors frames that add new content, but still allows several crops from the same frame.

\paragraph{Crop proposal and acceptance.}
Each proposal targets an object, its context, or a random region, and samples a rectangular, square, or elliptical crop.
We measure the content of a crop by the static voxels and the tracked points it shows.
Both are defined in 3D, so we can detect content that another reference already shows, even from a different frame.
Let $A_r$ be the content of crop $r$, and let $\Delta A_r$ be the part not shown by accepted references.
After the first reference, we accept a crop only if $A_r>0$, $\Delta A_r>0$, and $\Delta A_r/A_r\geq\eta$, which rejects mostly redundant crops.
Selection stops when the number of references reaches its limit or the proposal budget runs out.

\paragraph{Anchor frames and static sources.}
For simplicity, the main paper uses one anchor set $\mathcal{Q}$.
The implementation samples static anchors and handle anchors independently from the whole source video $\{0,\dots,G-1\}$.
For each training item, we draw a pool $\mathcal{Q}^{\mathrm{st}}$ of $1$ to $5$ static anchor frames uniformly from the frames with valid geometry.
We also draw once per item whether each guidance frame uses one or two of these anchors.
Guidance frame $t$ then projects the static points of its anchors $\mathcal{Q}^{\mathrm{st}}_t\subseteq\mathcal{Q}^{\mathrm{st}}$.
One anchor is the one nearest to source time $a+t$.
Two anchors are the pair that brackets $a+t$ when it exists, and otherwise the two nearest anchors.
In each static anchor frame, we exclude a padded box around every moving object, with a random padding.
Moving objects therefore enter the guidance videos only through motion handles, never through static points.
The handle anchors $\mathcal{Q}=\{e_0<e_1<\dots<e_n\}$ set when handles are born and retire, as described below.

\paragraph{Static block masking.}
We voxelize the static points of the anchor frames.
Let $v(\mathbf{p})$ be the voxel that contains point $\mathbf{p}$, and let $\mathcal{V}_{\mathrm{ref}}$ be the set of voxels visible in the reference images.
We also group voxels into coarse blocks, and $c(\mathbf{p})$ denotes the block that contains $\mathbf{p}$.
Each block $c$ draws a keep flag $\kappa_c\sim\operatorname{Bernoulli}(p_{\mathrm{keep}})$ once, with a small $p_{\mathrm{keep}}$.
It uses the same flag in all anchor and guidance frames.
Blocks with too few points always have $\kappa_c=0$.
We render a static point $\mathbf{p}$ only if
\begin{equation}
    v(\mathbf{p})\in\mathcal{V}_{\mathrm{ref}}
    \quad\text{or}\quad
    \kappa_{c(\mathbf{p})}=1.
    \label{eq:worldbend:static-mask}
\end{equation}
In plain words, a static point is rendered if a reference image already shows it, or if its block is randomly kept.
Reference-visible voxels are therefore exempt from random block masking.
Their points contribute to a guidance frame when its selected anchors contain them and they are visible from its camera.
Other static content appears only occasionally, so the model must also learn to complete unseen regions from the references and the text.

\paragraph{Handle lifecycle.}
Each motion handle is active in one consecutive span of guidance frames.
Handle $i$ is born at frame $b_i\in\mathcal{Q}$ and retires at frame $d_i\in\mathcal{Q}\cup\{G\}$, where $d_i=G$ means that it never retires.
With $e_{n+1}=G$, the handles active in the interval $[e_k,e_{k+1})$ are
\begin{equation}
    \begin{aligned}
        \mathbb{H}_k
        &= \bigl\{\,i \bigm| b_i\leq e_k<d_i\,\bigr\}\\
        &= \underbrace{\bigl\{\,i\in\mathbb{H}_{k-1}\bigm| d_i>e_k\,\bigr\}}_{\text{survivors}}
        \;\cup\;
        \underbrace{\bigl\{\,i \bigm| b_i=e_k\,\bigr\}}_{\text{new handles}},
    \end{aligned}
    \label{eq:worldbend:handle-lifecycle}
\end{equation}
with $\mathbb{H}_{-1}=\varnothing$.
The first line is the definition, and the second line is the update at anchor $e_k$, which keeps the survivors and adds the new handles.
The number of active handles is at most a budget $B$, drawn from $\{1,\dots,8\}$ for each item.
At each anchor $e_k$, an active handle survives with probability $p_{\mathrm{surv}}=0.7$ if it is still reliably tracked.
Otherwise, it retires and never returns.
New handles then fill the free slots.
Each new handle groups the tracks around a seed track visible at $e_k$, so $b_i=e_k$.
It keeps its birth frame, ring colors, and boundary colors until it retires.
In $\mathbf{F}^{\mathrm{rgb}}$, its center shows the colors observed at $b_i$, placed at the current positions of its tracks.
Its ring and boundaries appear only in $\mathbf{F}^{\mathrm{xyz}}$ (Sec.~\ref{supp:worldbend:representation}).

\paragraph{Composition.}
We render the guidance videos only at $K$ control frames, spaced uniformly over the target video, with $K\approx\frac{73}{124}T$.
At each guidance frame $t$, we project the kept static points of the anchors $\mathcal{Q}^{\mathrm{st}}_t$ into the target camera and keep the nearest point at each pixel.
We then draw the handles active at source time $a+t$ on top.
For half of the training items, we also remove RGB content inside random world-space blocks.
In such an item, each block $c$ of the static block masking draws a drop flag $\zeta_c\sim\operatorname{Bernoulli}(p_{\mathrm{drop}})$ once, with $p_{\mathrm{drop}}=0.25$, and keeps it in all guidance frames.
A rendered static or handle point $\mathbf{p}$ keeps its RGB color only if $\zeta_{c(\mathbf{p})}=0$, where $c(\mathbf{p})$ is the block at its current position.
In $\mathbf{F}^{\mathrm{rgb}}$, a removed point reveals the static content behind it or the viewport.
$\mathbf{F}^{\mathrm{xyz}}$ is unchanged.
The model thus learns to rely on XYZ where RGB is missing, which makes it robust to incomplete inputs.

\subsection{Reference Image Augmentation}
\label{supp:worldbend:reference-augmentation}

This subsection details how each accepted crop becomes a reference pair.
For crop $r$, let $\mathbf{P}_r^{\mathrm{rgb}}$ and $\mathbf{P}_r^{\mathrm{xyz}}$ be the patches cut from the source frame $\mathbf{x}_{s_r}$ and its XYZ map.
Let $\mathbf{M}_r^{\mathrm{src}}$ be the binary mask of the crop shape, which is a rectangle, a square, or an ellipse.
An augmentation operator $\mathcal{A}_r$ turns the patches into the reference pair
\begin{equation}
    \bigl(\mathbf{I}_r^{\mathrm{rgb}},\mathbf{I}_r^{\mathrm{xyz}}\bigr)
    = \mathcal{A}_r\!\left(
        \mathbf{P}_r^{\mathrm{rgb}},\mathbf{P}_r^{\mathrm{xyz}}
    \right).
    \label{eq:worldbend:reference-augmentation}
\end{equation}
The operator applies the same crop, rotation, scaling, and canvas placement to both images, so RGB and XYZ stay pixel-aligned.
It then perturbs the RGB colors and may erase parts of the XYZ map, but it never changes the encoded world coordinates.
These changes vary the appearance and the visible geometry, so the model learns to complete objects from partial observations.
All XYZ values use the shared encoding of Sec.~\ref{supp:worldbend:encoding}.

\paragraph{Spatial augmentation.}
Both modalities use the same affine map $\mathbf{u}'=\rho_r\mathbf{Q}(\theta_r)\mathbf{u}+\mathbf{b}_r$.
Here, $\mathbf{Q}(\theta_r)$ is a 2D rotation, $\rho_r$ is an isotropic scale, and $\mathbf{b}_r$ centers the crop on the output canvas.
The rotation aligns the axes of the sampled crop with the canvas.
The scale is reduced if needed, so that the whole crop fits on the canvas.
Let $\mathcal{T}_r^m$ be the resulting image warp for modality $m\in\{\mathrm{rgb},\mathrm{xyz}\}$, and $\mathcal{T}_r^{\mathrm{nn}}$ the same warp for masks.
RGB uses cubic interpolation, while XYZ and masks use nearest-neighbor interpolation.
We fill the pixels outside the crop shape and then warp each image:
\begin{equation}
    \begin{aligned}
        \bar{\mathbf{I}}_r^m
        &= \mathcal{T}_r^m\!\left(
            \mathbf{M}_r^{\mathrm{src}}\odot\mathbf{P}_r^m
            +(1-\mathbf{M}_r^{\mathrm{src}})g_r^m
        \right),\\
        \mathbf{M}_r
        &= \mathcal{T}_r^{\mathrm{nn}}(\mathbf{M}_r^{\mathrm{src}}),
    \end{aligned}
    \label{eq:worldbend:reference-spatial}
\end{equation}
where $\odot$ denotes element-wise multiplication.
Outside the crop, the RGB image is filled with a random gray value $g_r^{\mathrm{rgb}}=g_r$, and the XYZ map with $g_r^{\mathrm{xyz}}=0$ (black).
The warped mask $\mathbf{M}_r$ marks the crop on the output canvas.

\paragraph{Appearance augmentation and XYZ erasure.}
The final reference pair is
\begin{equation}
    \begin{aligned}
        \mathbf{I}_r^{\mathrm{rgb}}
        &= \mathbf{M}_r\odot
           \mathcal{J}_r(\bar{\mathbf{I}}_r^{\mathrm{rgb}};\mathbf{M}_r)
           +(1-\mathbf{M}_r)g_r,\\
        \mathbf{I}_r^{\mathrm{xyz}}
        &= (\mathbf{M}_r-\mathbf{E}_r)\odot
           \bar{\mathbf{I}}_r^{\mathrm{xyz}}.
    \end{aligned}
    \label{eq:worldbend:reference-appearance}
\end{equation}
The color transform $\mathcal{J}_r=\mathcal{S}_r\circ\mathcal{C}_r\circ\mathcal{B}_r$ changes brightness, contrast, and saturation in this order, each by a sampled factor.
Contrast is computed around the mean luminance inside $\mathbf{M}_r$ after the brightness change.
When no color perturbation is sampled, $\mathcal{J}_r$ is the identity.
The binary mask $\mathbf{E}_r\leq\mathbf{M}_r$ erases parts of the XYZ map, while the RGB image keeps its full appearance.
It consists of random rectangles and ellipses outside the motion handles.
Handle centers, rings, and boundaries are thus never erased, and part of the XYZ map always remains.
Erased XYZ pixels are black.
Finally, we shuffle the order of the reference pairs and keep the RGB and XYZ images of each pair together.

\paragraph{Parameter settings.}
Table~\ref{tab:worldbend:reference-augmentation} lists the settings used for all training data.
The crop angle and center offset are sampled when a crop is proposed.
The offset is relative to the initial crop width and height.
The XYZ erasure fraction is measured over the valid XYZ pixels outside the motion handles.
The canvas-area limit uses the $480{\times}832$ annotation grid and stays fixed when only the target video is refreshed at higher resolution.
\begin{table}[t]
    \centering
    \small
    \caption{Reference-image augmentation settings used for all training data.}
    \label{tab:worldbend:reference-augmentation}
    \setlength{\tabcolsep}{4pt}
    \begin{tabular*}{\linewidth}{@{\extracolsep{\fill}}ll@{}}
        \hline
        Parameter & Value \\
        \hline
        Object / context / random crop prob. & $0.225/0.55/0.225$ \\
        Rectangle / square / ellipse prob. & $0.4/0.2/0.4$ \\
        Source crop angle & $[-35^\circ,35^\circ]$ \\
        Crop center offset per axis & $[-0.25,0.25]$ \\
        Sampled resize scale & $[0.7,1.4]$ \\
        Minimum canvas side & $224$ pixels \\
        Canvas dimension multiple & $32$ pixels \\
        Maximum canvas area & $2\times480\times832$ pixels \\
        RGB color perturbation prob. & $0.9$ \\
        Brightness / contrast / saturation & $[0.9,1.1]$ each \\
        RGB gray padding value & $\{0,\ldots,255\}$ \\
        XYZ erasure probability & $0.3$ \\
        XYZ erasure fraction & $[0.2,0.5]$ \\
        Maximum erasure shapes & $6$ \\
        \hline
    \end{tabular*}
\end{table}

\subsection{Positional Encoding of the Inputs for H3}
\label{supp:worldbend:positions}

\begin{figure*}[t]
    \centering
    \includegraphics[width=\textwidth]{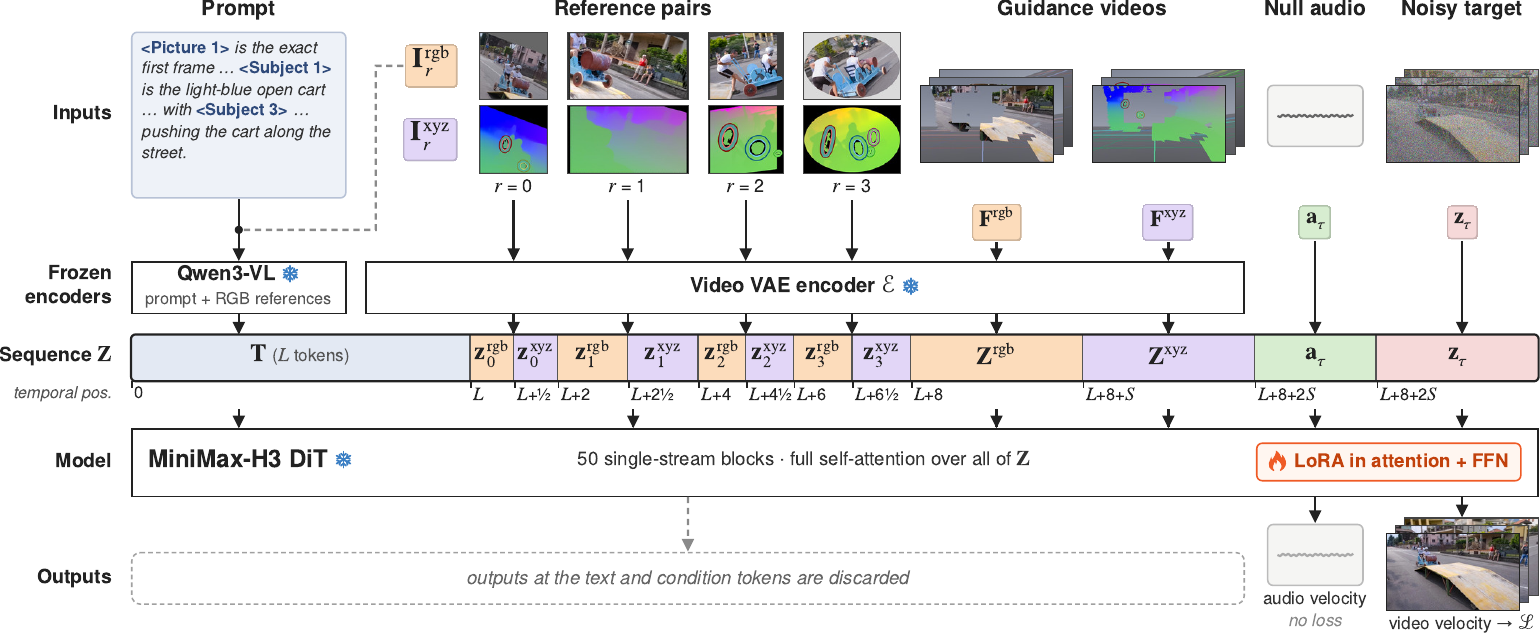}
    \caption{\textbf{Input and output streams of the adapted MiniMax-H3.}
    All inputs are packed into one sequence $\mathbf{Z}$ (Eq.~\eqref{eq:worldbend:packing}), which a single DiT processes with full self-attention.
    The frozen Qwen3-VL encoder reads the prompt with the RGB reference images to give the $L$ text tokens $\mathbf{T}$.
    The frozen VAE encoder $\mathcal{E}$ encodes each reference image and guidance video into the tokens directly below it, which share its color (\textcolor{figRgbOrange}{orange} for RGB, \textcolor{figXyzViolet}{violet} for XYZ).
    Only the target-video velocity is supervised by $\mathcal{L}$.
    The audio output receives no loss, and the outputs at the text and condition tokens are discarded.}
    \label{fig:supp:h3_structure}
\end{figure*}

This subsection details the positions of the input sequence $\mathbf{Z}$ in Eq.~\eqref{eq:worldbend:packing}.
Fig.~\ref{fig:supp:h3_structure} shows the input and output streams of the model.
The two images of a reference pair share the same spatial grid and spatial positions.
With text length $L=|\mathbf{T}|$, pair $r$ has the temporal position $L+2r$ for its RGB image and $L+2r+\frac{1}{2}$ for its XYZ image.
The two images of a pair are thus adjacent in time, and the half-step offset lets the model tell the two modalities apart.
The two guidance videos occupy consecutive spans of the native reference-video positions of H3, followed by the audio and target streams.
The semantic sequence $\mathbf{T}$ includes both text and RGB-derived features from the frozen Qwen3-VL encoder.
For the reference-preserving training branch $\mathbf{v}_{\mathrm{R}}$, we replace this sequence with the negative embedding and retain all visual and audio positions from $\mathbf{v}_{\mathrm{SR}}$.
The reference-free branch $\mathbf{v}_{\varnothing}$ uses the native target-only layout: its temporal origin changes, while target spatial positions and internal temporal spacing stay unchanged.

\subsection{Training Configuration}
\label{supp:worldbend:training}

\paragraph{Training data.}
We train on about 230k videos from SpatialVID-HQ~\cite{wang2025spatialvid} and 100k videos from OpenVidHD-0.4M, the high-resolution subset of OpenVid-1M~\cite{nan2025openvid}.
Each training sample is built from one monocular video (Sec.~\ref{sec:method:data}).
We discard videos whose reconstruction fails a quality check.
The target video $\{\mathbf{x}_{a+t}\}_{t=0}^{T-1}$ has $T=73$ to $192$ frames.
The source video $\{\mathbf{x}_s\}_{s=0}^{G-1}$ adds up to $16$ frames before it ($a\leq16$) and up to $32$ frames after it ($G-a-T\leq32$) as extra observations.
SpatialVID-HQ videos are used at $480{\times}832$ and $640{\times}1120$, and OpenVidHD videos at $768{\times}1344$.

\paragraph{Training stages.}
We fine-tune MiniMax-H3~\cite{minimax2026h3} with rank-64 LoRA adapters on 32 A100 GPUs for about five days.
Training has four stages, listed in Table~\ref{tab:supp:training-stages}.
The first stage learns the paired representation at the native $480{\times}832$ resolution of H3.
The next two stages raise the target resolution and the number of target frames.
The last stage mixes both datasets, and each sample is trained at the resolution of its own dataset.
Each stage starts from the weights of the previous stage with a new optimizer and learning-rate schedule.
The guidance videos are rendered at $352{\times}608$ in all stages.

\paragraph{Shared settings.}
All stages share the remaining settings.
The learning rate warms up over $100$ steps, gradients are clipped at a norm of $0.3$, and the training shift is $10$.
The training-time guidance of Sec.~\ref{sec:method:h3} uses $c_{\mathrm{S}}=4.5$ and $c_{\mathrm{R}}=4.0$.
We apply Eq.~\eqref{eq:worldbend:training-cfg} only when the sampled, unshifted noise level is at least $0.15$.
Below this threshold, we use $\widetilde{\mathbf{v}}=\mathbf{v}_{\mathrm{SR}}$ in the loss.
We evaluate the checkpoint after $3{,}000$ updates in stage 4, or $8{,}800$ updates across all four stages.

\begin{table}[t]
\centering
\caption{\textbf{Training stages.}
Resolution is the target-video resolution, and Frames is the range of target lengths.
LR is the peak learning rate, and Batch is the global batch size.
Steps is the number of optimizer updates within each stage.}
\label{tab:supp:training-stages}
\footnotesize
\setlength{\tabcolsep}{2.5pt}
\begin{tabular}{@{}clccccc@{}}
\toprule
Stage & Data & Resolution & Frames & LR & Batch & Steps \\
\midrule
1 & SpatialVID-HQ & $480{\times}832$ & 73--124 & 1e-4 & 32 & 3{,}200 \\
2 & SpatialVID-HQ & $640{\times}1120$ & 91--124 & 6e-5 & 32 & 1{,}600 \\
3 & OpenVidHD & $768{\times}1344$ & 107--192 & 3.5e-5 & 32 & 1{,}000 \\
4 & Both & mixed & 107--192 & 3.5e-5 & 32 & 3{,}000 \\
\bottomrule
\end{tabular}
\end{table}

\section{Task-Specific Input Construction}
\label{supp:worldbend:tasks}

\begin{figure*}[t]
    \centering
    \includegraphics[width=\textwidth]{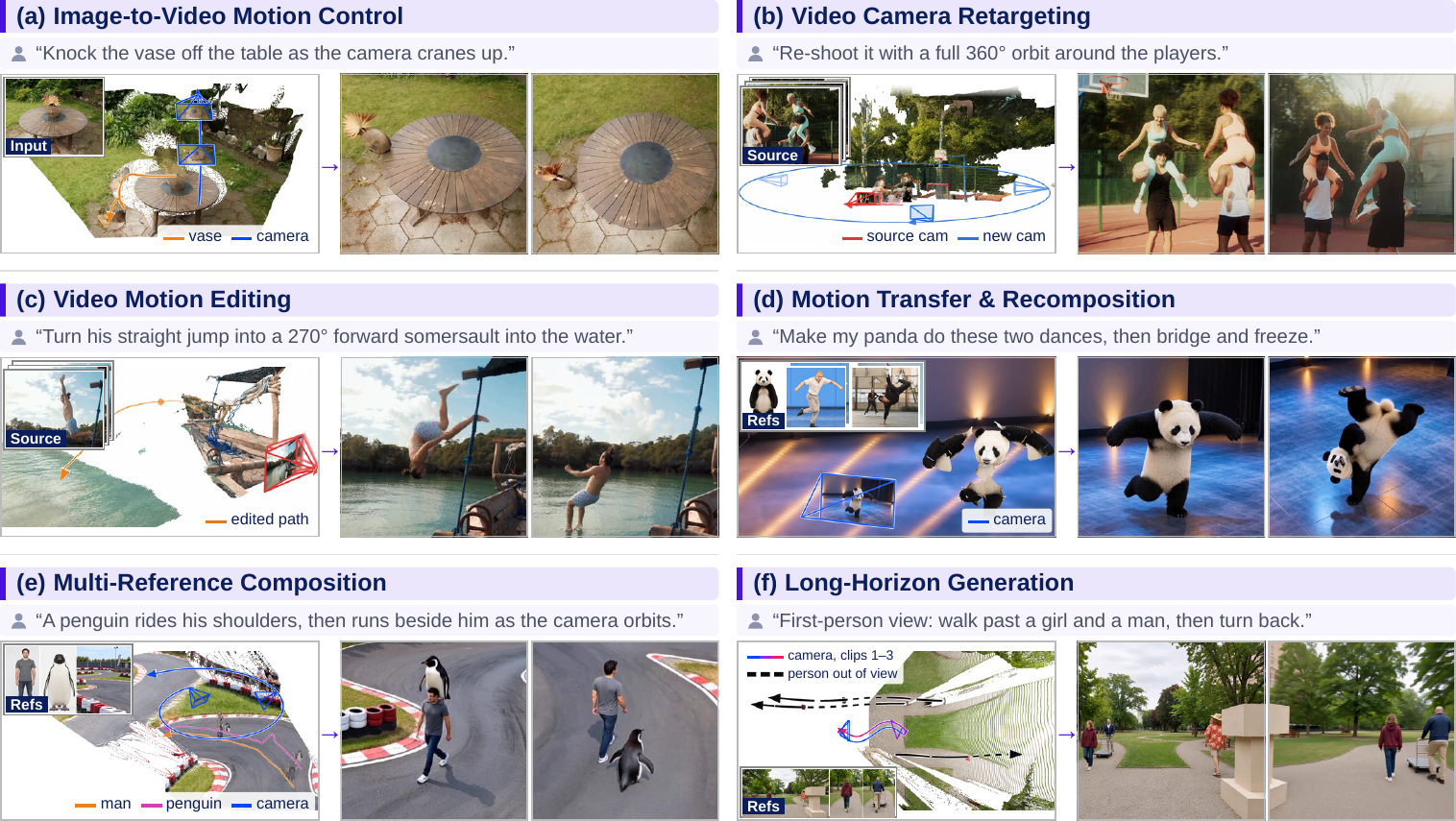}
    \caption{\textbf{Tasks supported by \method{}.}
    (a)--(f)~The same framework and model handle six 4D composition tasks.
    Each panel shows the user instruction, a view of the edited 4D scene with its object and camera trajectories, and two generated frames.}
    \label{fig:supp:framework_tasks}
\end{figure*}

This section details how each task in Sec.~\ref{sec:experiments:tasks} builds its reference images and guidance videos.
Every task uses the representation and renderer of Sec.~\ref{sec:method:representation}, the authored-scene conversion of Sec.~\ref{sec:method:inference}, and the two-stage inference of Sec.~\ref{sec:method:h3}.
The tasks differ only in which scene content, camera, and timing they keep from their sources.
None of these constructions requires task-specific training or paired source and edited videos.
Fig.~\ref{fig:supp:framework_tasks} shows one example per task.
We also describe bullet-time, an application of camera retargeting that we do not evaluate.

\paragraph{Common inference settings.}
References from a reconstructed scene come from user-selected source frames, two by default.
The first source frame forms a full-image pair.
Each later source frame adds crops around its visible regions, enlarged to include some surrounding context.
An imported image forms one full-image pair, and a video object uses its masked first frame.
The prompt cites these references in order as \texttt{<Picture $k$>}.
As in training, both guidance videos are rendered at the same $K\approx\frac{73}{124}T$ control frames, spaced uniformly over the target timeline.

\paragraph{Image-to-video motion control.}
The target is the first $T$ frames of a reconstructed video.
Only the first frame provides appearance; the reconstructed camera and object motion supplies the controls.
The single reference pair is the complete first frame and its XYZ map.
The static background comes from the first frame alone, and the viewport fills the remaining pixels.
All handles are born at frame $0$ ($b_i=0$) and stay active through the clip.
Each handle follows its tracked source motion, and the camera follows the reconstructed trajectory.
The source video is therefore the ground truth, and we compute the metrics against it.

\paragraph{Video camera retargeting.}
The scene keeps every reconstructed region at its original place, and every dynamic region follows its tracked motion.
Only the camera, the region visibility, and the reference masks may change.
Unlike training, the static base of each guidance frame comes from the source frames around its own time, not from a few anchor frames.
Target frame $t$ takes the foreground of source frame $t$, so moving objects leave no trails.
It also takes the static background of up to four nearby source frames, spaced five frames apart, which fills static regions hidden at time $t$.
The tracked handles at frame $t$ are drawn over this base.
In the second stage, $\mathbf{Z}^{\mathrm{src}}$ in Eq.~\eqref{eq:worldbend:two-stage} can include the original source video, resized to a fixed token budget, to supply more appearance detail.

\paragraph{Bullet-time.}
Bullet-time freezes the scene at chosen moments while the camera keeps moving, and then resumes the motion.
We implement it as camera retargeting with a paused source clock.
The user marks frozen ranges of target frames and picks a source start frame $s_0$.
Let $M\geq1$ be the number of target frames outside the frozen ranges, and let $m(t)$ count those that come before target frame $t$.
The source segment must satisfy $0\leq s_0$ and $s_0+M\leq G$.
Target frame $t$ then reads source frame
\begin{equation}
    s(t)=s_0+\min\bigl(m(t),\,M-1\bigr).
    \label{eq:worldbend:bullet-time}
\end{equation}
The $M$ non-frozen target frames thus play source frames $s_0,\dots,s_0+M-1$ in order.
Within a frozen range, $m(t)$ does not grow, so $s(t)$ holds the next source frame to play, or the last source frame if all motion has already played.
The guidance at target frame $t$ is built as in camera retargeting, but from source frame $s(t)$ instead of $t$, so the foreground, the static background, and the handles all follow $s(t)$.
The camera, in contrast, follows the authored path at target time $t$.
During a freeze, the scene therefore stays still in 3D while the camera moves around it.
The held source frame shows each object from only one viewpoint, so surfaces it does not observe have no guidance, and the model completes them from the references and the text.

\paragraph{Video motion editing.}
This task extends camera retargeting and gives tracked objects a new 3D motion.
An edited object can move, rotate, scale uniformly, or disappear, and the camera can also follow a new path.
For each object to edit, we lift its CoWTracker~\cite{cowtracker} tracks to 3D trajectories, which give its original motion.
The LLM agent groups these trajectories into local motion handles.
It then edits the motion of each handle by keying rotations, translations, or a uniform scale on top of the tracked motion.
We apply this added transform of each handle to the original 3D trajectory of each of its points.
The points thus keep their observed non-rigid motion, and we render the handles from these edited trajectories.

A tracked region counts as edited when its exported pose or visibility differs from the original at any frame.
We find the object of each edited region through the instance labels of its tracks.
We then remove the points inside the bounding box of this object from every source frame used by the static base.
The edited object thus appears in the guidance videos only as handles at the authored poses.
The reference images and the optional second-stage source video still show the original object and motion.

\paragraph{Motion transfer and recomposition.}
Motion transfer moves the performance in a source video, such as a dance, onto a new character, in a new scene and possibly along a new camera path.
We first load the source video as a video asset (Sec.~\ref{sec:method:inference}).
VGGT-Omega~\cite{vggt-omega} estimates its per-frame geometry and cameras, and the performer is segmented from a text prompt.
CoWTracker~\cite{cowtracker} tracks the points of the performer, and we lift the tracks to 3D trajectories with the estimated depth.
The performer is then split into compact regions that move approximately rigidly, such as the torso, upper arms, forearms, thighs, and lower legs, so that no region spans a joint.
The 3D tracks in each region form one source handle, which follows the tracked motion.
We preview these handles against the source video and correct tracking errors with rigid adjustments.

The new character comes from an image asset.
We split it into the matching body regions, which become handles with keyframed motion.
Through the Blender MCP tools, the LLM agent samples the world transform of each source handle over time.
For each region, it takes the rotation and center displacement relative to the pose in the first source frame and applies them to the matching handle of the new character.
It accounts for the different orientation and body size of the new character and bakes the result as keyframes.
The new character keeps its own placement and size, and the camera path is authored independently of the source viewpoint.
In the first stage, the model therefore follows the handles of the new character.
The source video remains available to the second stage, where $\mathbf{Z}^{\mathrm{src}}$ in Eq.~\eqref{eq:worldbend:two-stage} includes it, sampled at the source frames it plays on the output timeline.
The second-stage prompt cites it as \texttt{<Video $k$>} and asks the new character to follow its motion while keeping the target appearance, scene, and camera.

\paragraph{Multi-reference composition.}
The user starts from a reconstructed scene or an empty canvas and adds image assets, such as characters, objects, or a background photo.
Each image is lifted to a point cloud with MoGe-2~\cite{wang2025moge2} depth.
A text, point, or box prompt to SAM~3~\cite{carion2025sam3} can restrict the points to selected objects.
A background photo keeps all its points, so that it supplies per-pixel XYZ for the scene.
The user or the LLM agent places each asset with a translation, a rotation, and a constant uniform scale, so that its size and ground contact fit the scene.

Each image is then split into regions, and we fit a motion handle to each dynamic region.
A dynamic region should be a compact, connected patch that moves approximately rigidly, such as a torso or a cart chassis.
It should not be a whole silhouette with moving limbs.
Several patches, for example from the front and back views of one character, can share one motion.
The references show the full appearance of the object, and the model infers the motion of the parts without handles, as in training.

Each image asset contributes one reference pair, which is linked to its handles by shared XYZ coordinates and boundary colors.
Its RGB reference keeps the complete image, including the context outside the selected objects, and the prompt cites the references in order as \texttt{<Picture $k$>}.
A dynamic region can also be duplicated as a control-only copy.
The copy adds handles to the guidance videos but no new reference pair.

\paragraph{Long-horizon video generation.}
The user authors one 4D scene over the whole timeline, which can be much longer than the $C=192$ frames our model generates per call.
We split the timeline into overlapping clips.
The first clip covers frames $[0,C)$, and each later clip starts $O=39$ frames before the end of the previous one.
All clips are rendered from the same 4D scene, which acts as an explicit 3D memory.
A region that leaves the view and later returns therefore keeps its geometry and its reference images.
Each later clip is also conditioned on the last $O$ generated frames of the previous clip, which keeps consecutive clips continuous.
We drop the regenerated overlap frames of each clip and append the rest.
Each clip can have its own prompt.
Sec.~\ref{supp:worldbend:tasks:longHorizon} gives the settings for PROWBench.

\section{Evaluation Protocols}
\label{supp:worldbend:eval}

This section details the evaluation protocol of each task in Sec.~\ref{sec:experiments:tasks}, in the order of the task list.

\paragraph{VLM-based scoring.}
Video motion editing, motion transfer and recomposition, multi-reference composition, and long-horizon video generation have no ground-truth video.
We therefore score their results with Gemini~3.8~Flash~\cite{google2026gemini38flash}.
For each test case, every method generates two videos with different random seeds.
The VLM rates each video five times on each dimension, on a scale from $1$ (worst) to $5$ (best).
The score of a video is the mean of its five ratings, and the score of a method is the mean over both videos of all test cases.
The dimensions are visual quality, text alignment, and motion plausibility, plus scene consistency for multi-reference composition and long-horizon generation.
Sec.~\ref{supp:worldbend:vlmPrompts} lists the prompt templates and rubrics.

\subsection{Image-to-Video Motion Control}
\label{supp:worldbend:tasks:i2v}

\paragraph{Clips.}
Mixed-137 pools 37 long DAVIS~\cite{pont2017davis} clips and the 100 clips of Mixed-100.
Mixed-100 contains 25 clips from SpatialVID-HQ~\cite{wang2025spatialvid}, 25 from RealCam-Vid~\cite{zheng2025realcamvid}, and 50 from the SymphoMotion benchmark~\cite{zhang2026symphomotion}.
We estimate the camera poses and depth of the DAVIS clips with Depth Anything 3~\cite{dav3} and annotate Mixed-100 with ViPE~\cite{vipe}.
Every method generates $480{\times}832$ videos with its default frame count.
We resample the shared trajectories to this frame count before generation and align the generated frames with the source frames before scoring.

\paragraph{Source motion.}
Each clip carries camera-to-world poses, intrinsics, depth, and instance masks from the 4D annotation pipeline, together with dense CoWTracker~\cite{cowtracker} tracks lifted to 3D with the depth.
On DAVIS, we use the 37 of 39 reliably annotated clips for which all methods produce valid outputs.
Tracks seeded inside the dynamic mask of the first frame form the foreground candidates, and tracks seeded outside it and visible in the first frame form the background candidates.

\paragraph{Shared trajectories.}
We sample one control set per clip with a seed derived from the clip ID, so every method receives the same motion.
From the foreground candidates, the handle sampler of training selects up to four motion handles, each containing at least ten tracks.
The tracks of these handles form the foreground control.
We also keep a random 20\% of the background candidates.
Methods that cannot take camera poses as input use these background tracks to convey the camera motion.
A control point counts as visible only when its handle supports it and it projects in front of the camera inside the image.

\paragraph{Per-method conversion.}
Our model receives these handles directly.
Wan-Move, ATI, and Go-w-Track receive the 2D foreground and background tracks.
When there are more than 70 tracks, we keep 35 of each kind, with a seed shared by all three methods.
SymphoMotion receives the 3D foreground tracks with the camera poses and intrinsics.
VerseCrafter renders its control maps from the same depth, cameras, masks, and capped tracks.
We resample every trajectory to the generated length by linear interpolation in normalized time over the source span, without extrapolation.
The camera poses and intrinsics of SymphoMotion are resampled to its 81 frames in the same way.
ATI also takes a 121-step track file, which its pipeline maps to 81 frames.

\paragraph{Temporal alignment for scoring.}
The reference is the source video over the evaluated span of $F$ frames.
We sample a generated video with $F'$ frames at the frames $\mathrm{round}\big(\mathrm{linspace}(0,F'-1,F)\big)$.
Frame $i$ of every method thus corresponds to the same source time, and frame $0$ is the shared conditioning frame.
For VBench, we first convert all videos to a common frame count and frame rate.

\paragraph{Fidelity and region metrics.}
We compute PSNR and LPIPS~\cite{zhang2018lpips} between the full generated and source frames after temporal alignment.
For each frame, the region mask is the union of disks with a radius of 12 pixels around the visible foreground control points.
We compute R-PSNR and R-LPIPS on crops around this mask.
The mask comes from the shared trajectories, so it is identical across methods.

\paragraph{Camera metrics.}
We recover the camera poses of each generated video with VGGT-Omega~\cite{vggt-omega}.
We express both the generated and the reference poses relative to their first pose.
Let $\mathbf{R}_t$ and $\mathbf{g}_t$ be the reference rotation and translation at frame $t$, and let $\hat{\mathbf{R}}_t$ and $\hat{\mathbf{g}}_t$ be the generated ones.
We report
\begin{align}
\mathrm{Rot.}&=\frac{180}{\pi F}\sum_{t}\arccos\frac{\operatorname{tr}(\mathbf{R}_t^{\top}\hat{\mathbf{R}}_t)-1}{2},\\
\mathrm{Trans.}&=\frac{1}{F}\sum_{t}\big\lVert \mathbf{g}_t-\lambda\hat{\mathbf{g}}_t\big\rVert_2.
\end{align}
The scale $\lambda=\max\!\big(0,\sum_t\mathbf{g}_t^{\top}\hat{\mathbf{g}}_t/\sum_t\lVert\hat{\mathbf{g}}_t\rVert_2^2\big)$ removes the unknown monocular scale without rotating or reflecting the trajectory.
For a static generated camera, we set $\lambda=1$.
Rot.\ is in degrees, and Trans.\ is in the units of the reference reconstruction.

\paragraph{Track metrics.}
The queries are the shared control points that are visible and inside the image in frame $0$.
We track them in the generated video with CoWTracker~\cite{cowtracker}.
We compare the predicted tracks with the control trajectories at all later frames where both are visible.
EPE is the mean pixel distance over these point pairs, and PCK@1\% is the fraction of pairs with an error of at most $1\%$ of the frame diagonal.

\paragraph{Coverage.}
Full-frame and camera metrics use all clips.
Region and track metrics use only clips with at least one controlled foreground object.
The remaining clips control only the camera.

\paragraph{Per-benchmark results.}
Table~\ref{tab:supp:i2v-per-benchmark} reports the two sources of Mixed-137 separately.
Each score in Table~\ref{tab:experiments:i2v} is the clip-weighted mean of the DAVIS and Mixed-100 scores.

\begin{table*}[t]
\centering
\caption{\textbf{Per-benchmark image-to-video motion control.}
Table~\ref{tab:experiments:i2v} reports the clip-weighted mean over both benchmarks (Mixed-137).
PSNR and LPIPS measure pixel and perceptual fidelity to the source video.
R-PSNR and R-LPIPS measure the same in regions around the controlled object trajectories.
Rot.\ and Trans.\ are mean camera rotation error (degrees) and translation error.
EPE is mean track endpoint error (pixels), and PCK@1\% is the fraction of correctly tracked points.
The four VBench~\cite{huang2024vbench} scores are subject consistency (Subj.), background consistency (Bkg.), motion smoothness (Motion), and overall text consistency (Text).
Rows below the thin rule in each block are fine-tuned with our training recipe on Wan2.1 and MiniMax-H3 (\method{}), respectively.
Best values are in \textbf{bold} and second-best values are \underline{underlined}.}
\label{tab:supp:i2v-per-benchmark}
\footnotesize
\setlength{\tabcolsep}{3.5pt}
\begin{tabular}{@{}l cc cc cc cc cccc@{}} 
\toprule
& \multicolumn{2}{c}{Fidelity} & \multicolumn{2}{c}{Region fidelity} & \multicolumn{2}{c}{Camera} & \multicolumn{2}{c}{Track} & \multicolumn{4}{c}{VBench} \\
\cmidrule(lr){2-3}\cmidrule(lr){4-5}\cmidrule(lr){6-7}\cmidrule(lr){8-9}\cmidrule(l){10-13}
Method & PSNR$\uparrow$ & LPIPS$\downarrow$ & R-PSNR$\uparrow$ & R-LPIPS$\downarrow$ & Rot.$\downarrow$ & Trans.$\downarrow$ & EPE$\downarrow$ & PCK@1\%$\uparrow$ & Subj.$\uparrow$ & Bkg.$\uparrow$ & Motion$\uparrow$ & Text$\uparrow$ \\
\midrule
\multicolumn{13}{@{}l}{\emph{DAVIS}} \\
Wan-Move~\cite{chu2025wanmove} & 14.61 & 0.400 & 16.74 & 0.245 & 2.93 & 0.270 & 19.26 & 0.463 & 0.894 & 0.921 & 0.963 & 0.1586 \\
ATI~\cite{wang2025ati} & 15.40 & 0.389 & 17.23 & 0.227 & 5.18 & 0.290 & 12.85 & 0.533 & 0.898 & 0.926 & 0.965 & 0.1612 \\
SymphoMotion~\cite{zhang2026symphomotion} & 14.89 & 0.415 & 15.63 & 0.307 & 3.84 & 0.294 & 77.31 & 0.147 & 0.889 & \underline{0.928} & 0.961 & 0.1633 \\
VerseCrafter~\cite{zheng2026versecrafter} & 13.40 & 0.501 & 14.83 & 0.325 & 7.43 & 0.453 & 61.51 & 0.174 & 0.903 & 0.927 & 0.969 & 0.1627 \\
Go-w-Track~\cite{namekata2026gowiththetrack} & 15.52 & 0.381 & 17.64 & 0.218 & 5.94 & 0.247 & 10.84 & 0.712 & 0.884 & 0.924 & 0.964 & 0.1604 \\
4Director~\cite{2026-4Director} & 15.12 & 0.395 & 16.88 & 0.238 & 4.62 & 0.268 & 15.84 & 0.512 & \underline{0.904} & 0.927 & 0.965 & \underline{0.1651} \\
GenCine~\cite{2026Gencine} & 15.21 & 0.391 & 17.02 & 0.233 & 3.12 & 0.209 & \underline{7.41} & 0.781 & 0.895 & 0.925 & 0.966 & 0.1624 \\
\cmidrule(l{2pt}r{2pt}){1-13}
Wan2.1 (Ours) & \underline{15.82} & \underline{0.362} & \underline{18.37} & \underline{0.196} & \underline{2.82} & \underline{0.198} & 7.65 & \underline{0.798} & 0.891 & \underline{0.928} & \underline{0.970} & 0.1645 \\
\method{} (Ours) & \textbf{15.93} & \textbf{0.352} & \textbf{18.54} & \textbf{0.181} & \textbf{2.71} & \textbf{0.186} & \textbf{6.92} & \textbf{0.836} & \textbf{0.905} & \textbf{0.929} & \textbf{0.971} & \textbf{0.1662} \\
\midrule
\multicolumn{13}{@{}l}{\emph{Mixed-100}} \\
Wan-Move~\cite{chu2025wanmove} & 16.65 & 0.322 & 19.26 & 0.201 & 3.74 & 0.473 & 10.53 & 0.640 & 0.914 & 0.940 & 0.974 & 0.2337 \\
ATI~\cite{wang2025ati} & 17.39 & 0.315 & 20.16 & 0.187 & 3.82 & 0.419 & 9.30 & 0.681 & 0.916 & 0.941 & 0.973 & 0.2339 \\
SymphoMotion~\cite{zhang2026symphomotion} & 16.22 & 0.381 & 18.61 & 0.243 & 4.35 & 0.476 & 38.23 & 0.356 & 0.899 & 0.938 & 0.969 & 0.2339 \\
VerseCrafter~\cite{zheng2026versecrafter} & 15.42 & 0.398 & 17.85 & 0.262 & 4.91 & 0.552 & 34.76 & 0.392 & 0.912 & 0.939 & 0.975 & \underline{0.2344} \\
Go-w-Track~\cite{namekata2026gowiththetrack} & 17.21 & 0.318 & 19.94 & 0.192 & 3.95 & 0.446 & 8.94 & 0.702 & 0.907 & 0.937 & 0.971 & 0.2322 \\
4Director~\cite{2026-4Director} & 16.83 & 0.331 & 19.42 & 0.208 & 3.68 & 0.438 & 14.27 & 0.592 & \underline{0.917} & 0.942 & 0.975 & 0.2331 \\
GenCine~\cite{2026Gencine} & 16.94 & 0.327 & 19.58 & 0.205 & 3.44 & 0.392 & 7.13 & \underline{0.831} & 0.910 & 0.939 & 0.973 & 0.2328 \\
\cmidrule(l{2pt}r{2pt}){1-13}
Wan2.1 (Ours) & \underline{17.97} & \underline{0.304} & \underline{21.68} & \underline{0.151} & \underline{3.36} & \underline{0.371} & \underline{6.97} & 0.812 & 0.914 & \underline{0.943} & \textbf{0.977} & 0.2337 \\
\method{} (Ours) & \textbf{18.08} & \textbf{0.297} & \textbf{21.86} & \textbf{0.139} & \textbf{3.12} & \textbf{0.342} & \textbf{6.58} & \textbf{0.862} & \textbf{0.918} & \textbf{0.944} & \underline{0.976} & \textbf{0.2352} \\
\bottomrule
\end{tabular}
\end{table*}

\subsection{Video Camera Retargeting}
\label{supp:worldbend:tasks:camretarget}

\paragraph{Cases.}
The sources are the Pexels videos of the Vista4D evaluation set~\cite{lin2026vista4d}.
We annotate them with our 4D annotation pipeline, using VGGT-Omega~\cite{vggt-omega} for depth, cameras, and intrinsics.
We evaluate two groups of cases.
The \emph{small viewpoint change} paths are the 77 original camera requests of Vista4D on 37 videos, with viewpoint changes of $5^\circ$--$117^\circ$ (mean $48^\circ$).
We exclude the two requests of one further video, whose annotation does not cover the released clip.
The \emph{large viewpoint change} paths are 20 target paths with changes of $70^\circ$--$360^\circ$, authored in Blender with the workflow of Sec.~\ref{sec:method:inference}.
Every method receives the same source frames, reconstruction, caption, and per-frame target cameras and intrinsics.
Each baseline builds its own conditioning from these shared inputs, so that the comparison is fair.

\paragraph{Per-method settings.}
We compare with Holo4D-14B~\cite{lan2026holo4d}, Vista4D~\cite{lin2026vista4d}, CameraAnything~\cite{li2026cameraanything}, and DepthDirector~\cite{chen2026depthdirector}.
Table~\ref{tab:supp:camretarget-settings} lists the generation settings.
Each method keeps its default resolution and length.
Baselines with fewer frames than the timeline receive target cameras sampled uniformly over it.

\begin{table}[ht]
    \centering
    \caption{Generation settings for camera retargeting. Our backbone is guidance-distilled and uses no classifier-free guidance.}
    \label{tab:supp:camretarget-settings}
    \footnotesize
    \setlength{\tabcolsep}{3pt}
    \begin{tabular}{@{}lcccc@{}}
        \toprule
        Method & Resolution & Frames & Steps & CFG \\
        \midrule
        Holo4D-14B & $384{\times}672$ & 49 & 50 & 5 \\
        Vista4D & $720{\times}1280$ & 49 & 50 & 5 \\
        CameraAnything & $480{\times}832$ & 81 & 50 & 5 \\
        DepthDirector & $704{\times}1280$ & 81 & 50 & 5 \\
        Ours & $640{\times}1120$ / $480{\times}832$ & 124 & 30 / 50 & 1 \\
        \bottomrule
    \end{tabular}
\end{table}

\paragraph{Temporal alignment.}
We place $F=49$ samples uniformly over the 124-frame timeline and take, for each sample, the output frame nearest in normalized time.
For the 49-frame baselines, these are exactly their generated frames.
For CameraAnything and DepthDirector, they lie within one timeline frame of the samples.
The selected frames are resized to $384{\times}672$ and encoded at 16 FPS, and the target cameras are taken at the same samples.

\paragraph{Camera metrics.}
We run VGGT-Omega on each metric clip with the same configuration and checkpoint as for the source.
Let $(\mathbf{R}_t,\mathbf{c}_t)$ be the target camera-to-world rotation and center at sample $t$, and let $(\hat{\mathbf{R}}_t,\hat{\mathbf{c}}_t)$ be the recovered ones.
Both sequences are expressed relative to their first pose.
The recovered cameras have an unknown scale, so we scale their centers by
\begin{equation}
    \lambda=\frac{\lVert \mathbf{C}-\bar{\mathbf{C}}\rVert_F}{\lVert \hat{\mathbf{C}}-\bar{\hat{\mathbf{C}}}\rVert_F}.
\end{equation}
Here, $\mathbf{C}$ stacks the target centers and $\bar{\mathbf{C}}$ is their mean, and $\hat{\mathbf{C}}$ and $\bar{\hat{\mathbf{C}}}$ are the same for the recovered centers.
We apply no further rotation alignment.
Let $\mathbf{P}_t$ and $\hat{\mathbf{P}}_t$ be the target pose and the scaled recovered pose.
The relative pose error between samples $t$ and $t+1$ is $\mathbf{E}_t=(\mathbf{P}_t^{-1}\mathbf{P}_{t+1})^{-1}\hat{\mathbf{P}}_t^{-1}\hat{\mathbf{P}}_{t+1}$, and we compute
\begin{align}
    \mathrm{ATE}&=\Big(\tfrac{1}{F}\textstyle\sum_t\lVert\mathbf{c}_t-\lambda\hat{\mathbf{c}}_t\rVert_2^2\Big)^{1/2},\\
    \mathrm{RPE\text{-}T}&=\Big(\tfrac{1}{F-1}\textstyle\sum_t\lVert\operatorname{trans}(\mathbf{E}_t)\rVert_2^2\Big)^{1/2},\\
    \mathrm{RPE\text{-}R}&=\Big(\tfrac{1}{F-1}\textstyle\sum_t\angle(\mathbf{E}_t)^2\Big)^{1/2},
\end{align}
where $\operatorname{trans}(\cdot)$ and $\angle(\cdot)$ give the translation and the rotation angle (in degrees) of a pose.
We use the Holo4D implementation of these metrics.
We divide ATE and RPE-T by the RMS extent of the target trajectory, $\lVert\mathbf{C}-\bar{\mathbf{C}}\rVert_F/\sqrt{F}$, so that scenes of different scales can be averaged.
The recovered cameras come from an estimator rather than ground truth, so they can fail on generated content.

\paragraph{VBench.}
The text-consistency dimension uses the source caption, which is shared by all methods.
Imaging quality uses VBench's default preprocessing, which resizes every clip to the same resolution.

\subsection{Video Motion Editing}
\label{supp:worldbend:tasks:motionEdit}

\paragraph{Case construction.}
We collect 9 videos from online sources and prior work and define one or two edits per video, which gives 13 cases.
Each case specifies a source video, an editing prompt, and edited object trajectories.
We recover the 3D trajectories of the source objects with VGGT-Omega~\cite{vggt-omega} and CoWTracker~\cite{cowtracker}.
An LLM agent then authors the edited motion in Blender from these trajectories and the prompt.

\paragraph{Baseline inputs.}
Edit-by-Track~\cite{2026-editbytrack} receives the source video and the edited trajectories.
Wan-Move, ATI, and Go-w-Track are image-to-video models, so they receive only the first source frame and the edited target trajectories.

\paragraph{Scoring.}
We score visual quality, text alignment, and motion plausibility with the VLM-based scoring of Sec.~\ref{supp:worldbend:eval}, using two generations per case and five ratings per video.

\subsection{Motion Transfer and Recomposition}
\label{supp:worldbend:tasks:recomposition}

\paragraph{Case construction.}
Reference videos provide motion patterns, such as a short dance, and reference images provide characters or poses.
We randomly combine these references, and an LLM agent writes a shot script for each combination.
We select 10 of these cases.

\paragraph{Baseline inputs.}
Seedance~2.0~\cite{bytedance2026seedance2}, MiniMax-H3~\cite{minimax2026h3}, and LynnReal-Omni~\cite{lynnreal2026omni} receive the reference media, a blockout video that sets the positions and the camera path, and the shot-script prompt.

\paragraph{Scoring.}
Scoring follows video motion editing (Sec.~\ref{supp:worldbend:tasks:motionEdit}).

\subsection{Multi-Reference Composition}
\label{supp:worldbend:tasks:multiRef}

We create reference images of characters and scene backgrounds with image generation models.
We give an LLM agent an initial description of the intended scene or rough motion trajectories.
The agent builds a 3D blockout of the scene in Blender and writes a shot script that specifies object placement, object motion, and the camera path.
We select 11 of the resulting cases.
Seedance~2.0~\cite{bytedance2026seedance2}, MiniMax-H3~\cite{minimax2026h3}, and LynnReal-Omni~\cite{lynnreal2026omni} receive the rendered blockout video, the RGB reference images, and the text prompt.
The prompt associates each blockout object with its appearance reference.
For our model, we reconstruct a point cloud of the background scene with MoGe-2~\cite{wang2025moge2} or VGGT-Omega~\cite{vggt-omega}.
We use the same assets, object motion, and camera path to build the paired RGB/XYZ reference images and guidance videos.
We score visual quality, text alignment, motion plausibility, and scene consistency with the VLM-based scoring of Sec.~\ref{supp:worldbend:eval}.

\subsection{Long-Horizon Video Generation}
\label{supp:worldbend:tasks:longHorizon}

This task tests whether a method follows the intended motion and keeps the scene consistent when objects leave and re-enter the view.

\paragraph{Benchmark records.}
Each of the ten PROWBench~\cite{prowbench2026} recordings spans 30\,s at 30\,FPS (900 frames) and is rendered at $720{\times}1280$ from one first-person or follow camera.
It provides the scene geometry, the world transform of every entity at each frame, the camera calibration, and three structural proxy videos: white, mixed, and colored oriented boxes.
Its prompt describes the world and the participants and lists timed actions.

\paragraph{Scene authoring for our model.}
We first replay each recording in Blender by importing its geometry and baking the recorded entity and camera transforms on the 900-frame timeline.
The replayed transforms match the records.
We then generate one or two reference images per case from the world and participant descriptions.
Each image is lifted with MoGe-2~\cite{wang2025moge2}, and SAM~3~\cite{carion2025sam3} segments one dynamic region per recorded participant.
The remaining points form the static environment.
Guided by the replayed scene and the action timeline, the agent authors the motion of the participants and the camera on a 481-frame timeline.
At 16\,FPS, this timeline covers the full recording.

\paragraph{Clip-wise generation with our model.}
Our model generates at most $C=192$ frames per call.
We therefore split the 481-frame timeline into three clips covering frames $[0,192)$, $[153,345)$, and $[306,481)$, so that consecutive clips overlap by $O=39$ frames.
Each clip is converted as an independent authored scene.
Its first camera defines the world frame, and it has its own reference pairs, XYZ normalization, and control frames.
The authored motion keeps its timing on the full timeline.
Each clip runs the two-stage inference of Eq.~\eqref{eq:worldbend:two-stage} at $768{\times}1344$ with $N=30$ steps.
For every clip after the first, the video VAE encodes the last $O$ accepted frames of the second-stage video as one guide latent $\mathbf{g}$.
We add $0.999\,\mathbf{g}+0.001\,\boldsymbol{\epsilon}$, with Gaussian noise $\boldsymbol{\epsilon}$, to the conditioning of both stages.
These guide tokens share the temporal positions of the first $O$ frames of the clip and stay at a nearly clean diffusion time.
The whole clip, including its overlap, is denoised from fresh noise.
We then discard its first $O$ frames and append the rest.
The final video has 481 frames, or 30.06\,s at 16\,FPS.

\paragraph{Baselines.}
Seedance~2.0~\cite{bytedance2026seedance2}, MiniMax-H3~\cite{minimax2026h3}, and LynnReal-Omni~\cite{lynnreal2026omni} receive the official mixed proxy video, as specified by the PROWBench protocol~\cite{prowbench2026}.
Each baseline generates the recording in three consecutive windows, which match the frames our model keeps from its three clips.
Each window receives the matching proxy segment and prompt.
Every window after the first is also conditioned on the last generated frame of the previous window.
We concatenate the windows into one 30-second video.

\paragraph{Scoring.}
We score visual quality, text alignment, motion plausibility, and scene consistency with the VLM-based scoring of Sec.~\ref{supp:worldbend:eval}.

\section{User Study}
\label{supp:worldbend:userStudy}

This section details the user study of Sec.~\ref{sec:experiments:results}, whose preference scores are in Table~\ref{tab:experiments:userStudy}.
Its 9, 5, and 4 cases come from the test sets of multi-reference composition, motion transfer and recomposition, and video motion editing (Secs.~\ref{supp:worldbend:tasks:multiRef}, \ref{supp:worldbend:tasks:recomposition}, and~\ref{supp:worldbend:tasks:motionEdit}).

\begin{figure*}[t]
    \centering
    \setlength{\tabcolsep}{2pt}
    \begin{tabular}{cc}
        \includegraphics[width=0.49\textwidth]{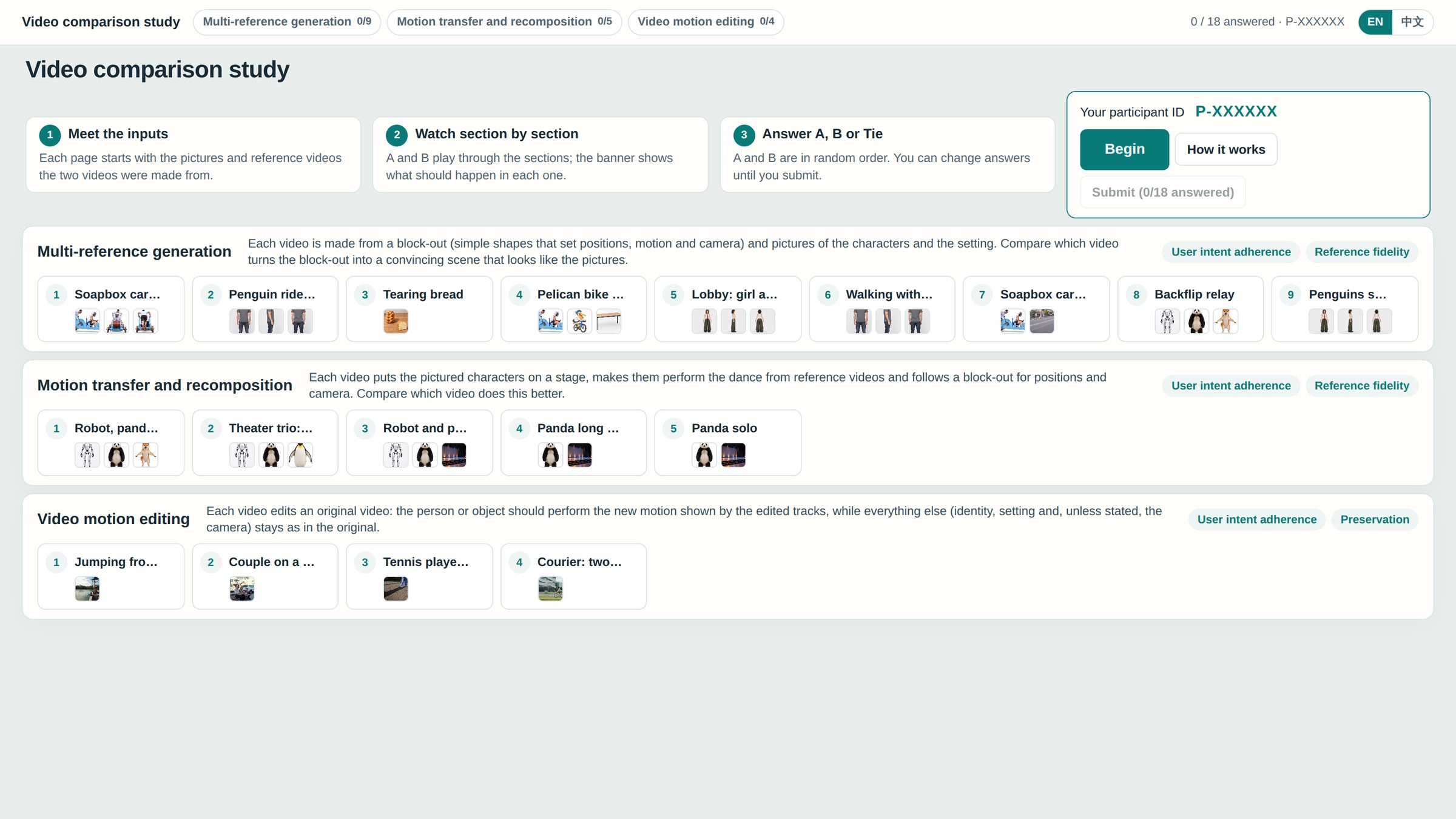} &
        \includegraphics[width=0.49\textwidth]{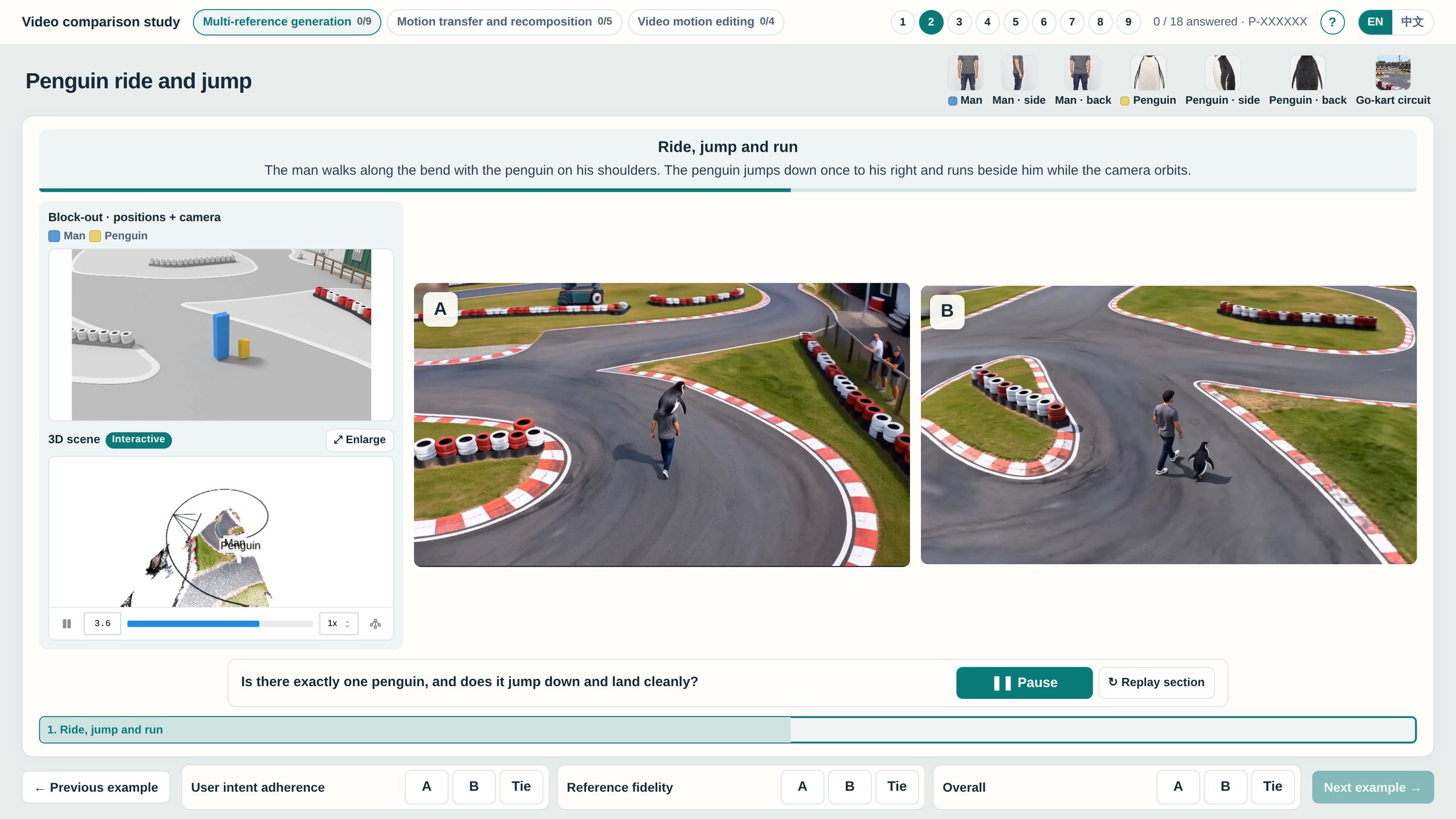} \\
        \small (a) Overview page & \small (b) Multi-reference composition \\[4pt]
        \includegraphics[width=0.49\textwidth]{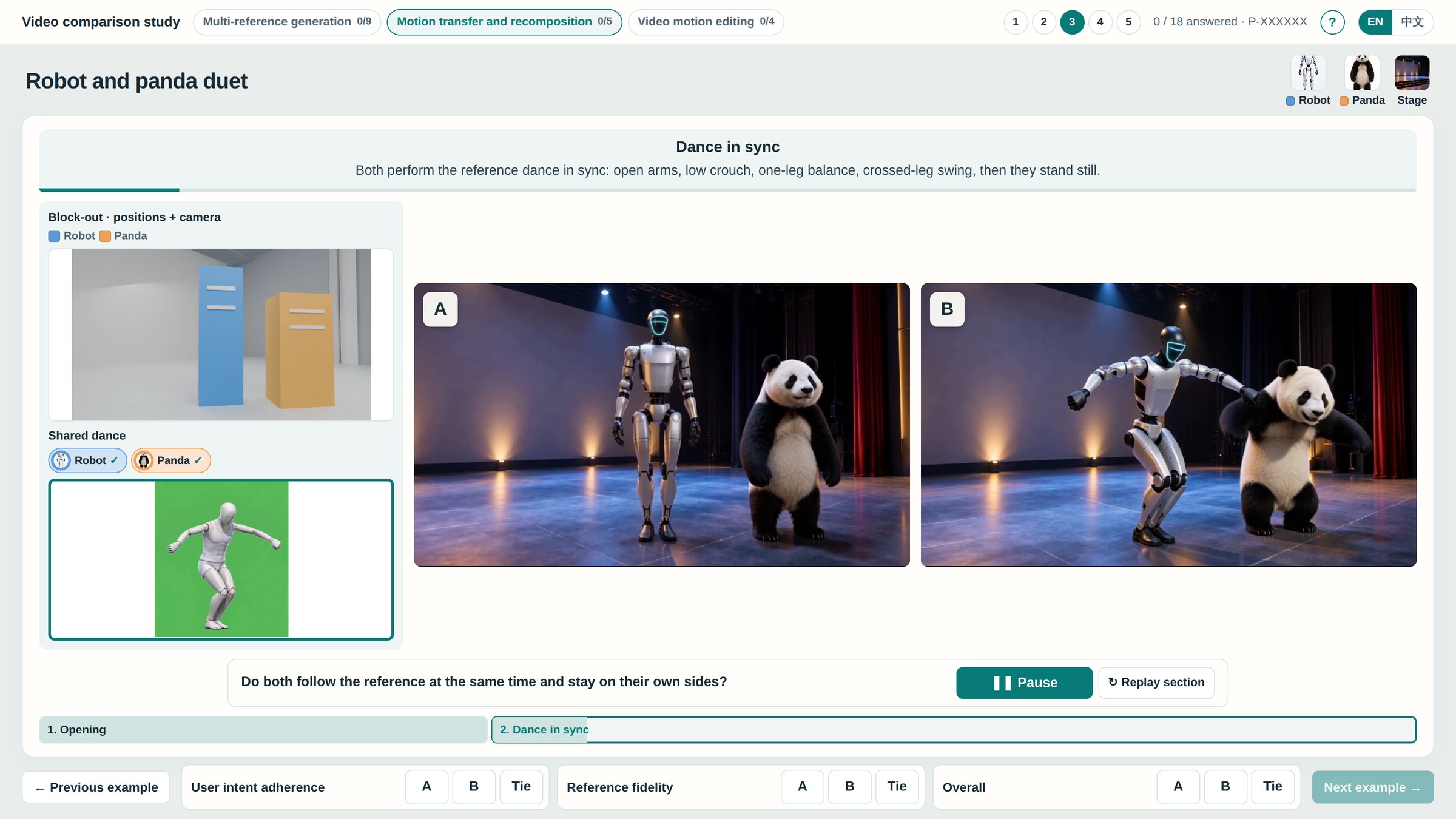} &
        \includegraphics[width=0.49\textwidth]{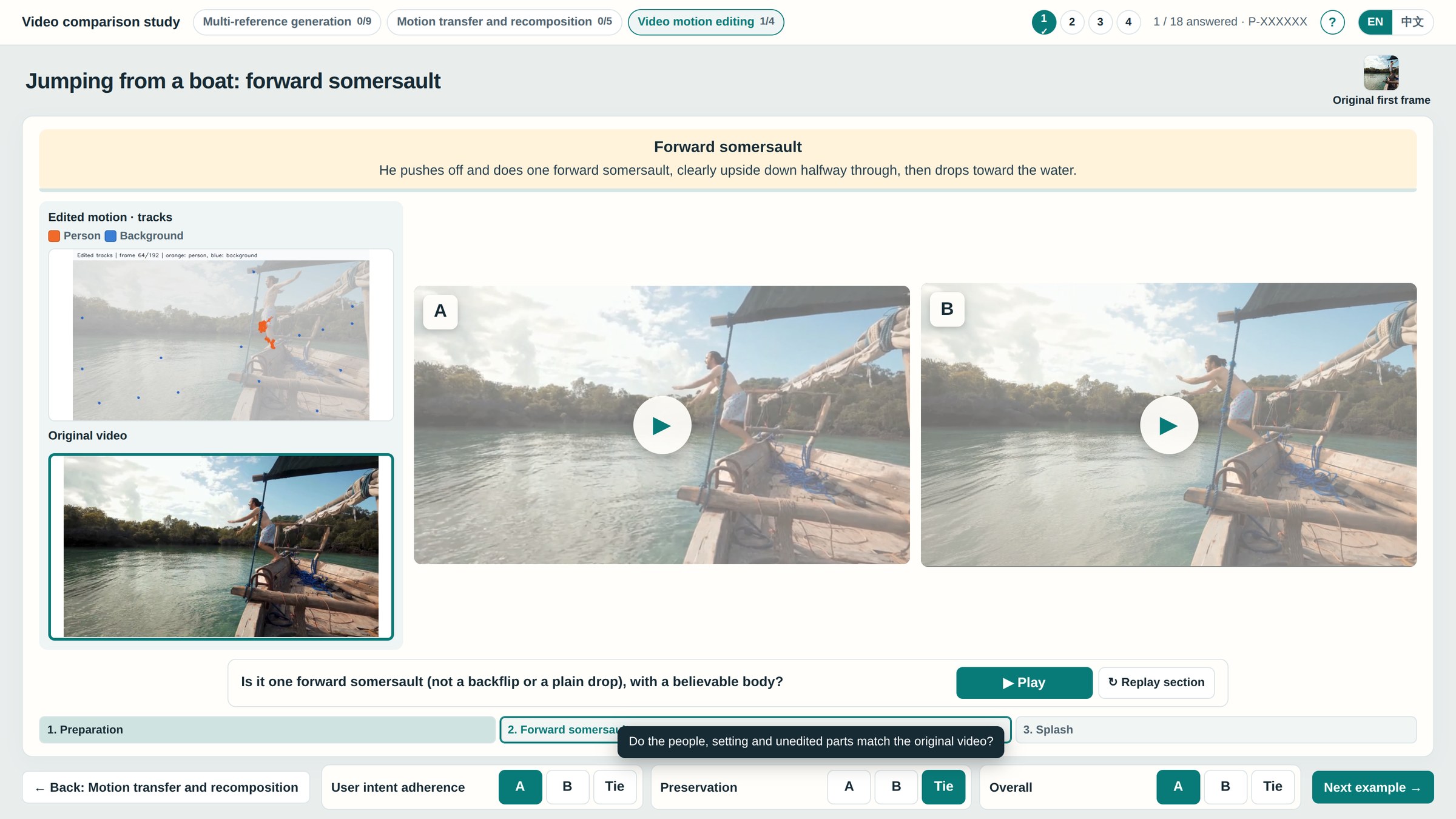} \\
        \small (c) Motion transfer and recomposition & \small (d) Video motion editing with answers \\
    \end{tabular}
    \caption{\textbf{User study interface.}
    \textbf{(a)}~The overview page lists the tasks, their cases, and the criteria of each task.
    \textbf{(b)--(d)}~Each comparison page shows the inputs on the left and videos A and B on the right.
    The top banner describes the current section, and the bar below the videos marks the section that is playing.
    Participants answer the three questions in the bottom bar.
    In \textbf{(d)}, the participant has chosen A, tie, and A, and hovering a question shows its meaning.
    Participant IDs are masked.}
    \label{fig:supp:userStudyUI}
\end{figure*}

\paragraph{Interface.}
Each comparison has its own web page (Fig.~\ref{fig:supp:userStudyUI}).
The left column shows the inputs, namely the reference images and the blockout video or the source video with the edited tracks.
Multi-reference composition also shows a 3D view of the authored scene, and motion transfer shows the reference dance video.
Videos A and B play side by side, and participants are not told which method produced each.
\method{} appears on each side about equally often.
Each case is split into one to five timed sections, each with a short description of the intended action, and participants can replay any section.

\paragraph{Questions.}
Participants answer three questions per comparison with A, B, or tie.
\emph{Intent} asks whether the actions, positions, and camera follow the blockout or the edited tracks.
\emph{Fidelity} asks whether the characters and the scene match the reference images, or the source video in motion editing.
\emph{Overall} asks which video is better overall.

\paragraph{Participants and ethics.}
We arrange the 36 comparisons into two fixed questionnaires, each with one comparison per case, or 18 in total.
Each new participant receives the questionnaire that fewer participants have taken.
Twenty participants submitted a questionnaire, 11 for the first and 9 for the second, and none of them was involved in this work.
We also keep the saved partial answers of participants who did not finish the questionnaire.
All participants gave informed consent, could stop at any time, and volunteered without payment.
An email address was optional and is not part of the analyzed data.

\paragraph{Preference score.}
Let $n_{\mathrm{W}}$, $n_{\mathrm{T}}$, and $n_{\mathrm{L}}$ be the numbers of answers in which \method{} wins, ties, and loses against a baseline.
The preference score in Table~\ref{tab:experiments:userStudy} is
\begin{equation}
    P = 100\,(n_{\mathrm{W}}+0.5\,n_{\mathrm{T}})\,/\,(n_{\mathrm{W}}+n_{\mathrm{T}}+n_{\mathrm{L}}),
\end{equation}
so $P>50$ favors \method{}.
We compute $P$ for each question, baseline, and task, and also from the pooled answers of all tasks.

\section{Ablations and Analysis}
\label{supp:worldbend:analysis}

This section gives the details of the ablations, studies the switch ratio of two-stage inference, reports the inference time and agent cost, and measures reference binding accuracy.

\subsection{Ablation Details}
\label{supp:worldbend:trainingAblation}

This subsection details the ablations of Sec.~\ref{sec:experiments:ablation}.
Table~\ref{tab:supp:moreAblation} lists all variants, and Table~\ref{tab:experiments:training-ablation} shows a subset of them.

\paragraph{Variants.}
The full-model configuration uses a training shift of $10$ and the scales $c_{\mathrm{S}}=4.5$ and $c_{\mathrm{R}}=4.0$ in Eq.~\eqref{eq:worldbend:training-cfg}.
Each variant changes one setting and keeps the other settings of Sec.~\ref{supp:worldbend:training}.
The training shift moves the sampled diffusion times toward high noise levels, where the model sets layout and motion.
A larger shift therefore spends more training steps on these noise levels.
Shift $5.0$ weakens this bias, and shift $2.22$ is the default schedule of the pretrained H3.
The variant $c_{\mathrm{R}}=2.0$ keeps $c_{\mathrm{S}}=4.5$ and lowers the scale of the VAE-reference group, so the training target uses weaker guidance from the reference images and guidance videos.
The representation variants remove $\mathbf{F}^{\mathrm{xyz}}$ or $\mathbf{F}^{\mathrm{rgb}}$ from the inputs (Sec.~\ref{sec:experiments:ablation}).

\paragraph{Training budget.}
Each trained variant starts from the stage-1 checkpoint at step $3{,}200$ (Table~\ref{tab:supp:training-stages}).
It is then trained for $4{,}000$ more steps at $480{\times}832$ with a batch size of $32$.

\paragraph{Evaluation.}
We evaluate all variants on two tasks.
For image-to-video motion control, we follow the protocol of Sec.~\ref{supp:worldbend:tasks:i2v} on Mixed-137 and report EPE, PCK@1\%, and R-LPIPS.
For camera retargeting, we use the 20 large viewpoint change paths of Sec.~\ref{supp:worldbend:tasks:camretarget} and report RPE-R, ATE, and imaging quality.
These paths render the guidance from views far from the source cameras, so they differ most from the training inputs.
All variants receive the same inputs and seeds and, except w/o two-stage, use two-stage inference with $k/N=0.4$.

\paragraph{Results.}
Removing either guidance video hurts both tasks.
Without $\mathbf{F}^{\mathrm{xyz}}$, R-LPIPS and the camera errors are the higher of the two (R-LPIPS $0.185$, RPE-R $0.86^\circ$), since handles can bind to the wrong reference and the geometry cue is lost.
Without $\mathbf{F}^{\mathrm{rgb}}$, EPE is higher ($8.97$) and imaging quality is lower ($0.631$).
Lowering the shift degrades all six metrics, and the drop grows as the shift decreases.
EPE rises from $6.67$ to $7.08$ at shift $5.0$ and to $7.86$ at shift $2.22$, and RPE-R rises from $0.47^\circ$ to $0.58^\circ$ and $0.79^\circ$.
Training on high-noise timesteps is therefore important for following the controls.
Lowering $c_{\mathrm{R}}$ to $2.0$ changes motion accuracy only slightly (EPE $6.94$, RPE-R $0.53^\circ$).
However, among the shift and $c_{\mathrm{R}}$ variants, it gives the highest R-LPIPS ($0.165$) and the lowest imaging quality ($0.649$).
Reference guidance in the training target thus mainly preserves appearance.

\paragraph{Cross-time reprojection and two-stage inference.}
Table~\ref{tab:supp:moreAblation} also ablates two components that Table~\ref{tab:experiments:training-ablation} does not include.
\emph{W/o cross-time reprojection} builds the training inputs with inpainting-style masking instead (Fig.~\ref{fig:4d_masking}a, middle rows).
Guidance frame $t$ is then the target frame $\mathbf{x}_{a+t}$ itself, with an XYZ map from the depth of the same frame.
A padded box around each moving object is masked out and follows the object over time.
All motion handles are born at the first frame and never retire.
This variant can therefore copy the visible target pixels, and its inputs differ from those rendered at inference.
\emph{W/o two-stage inference} needs no training.
It uses the full model, but runs the adapted model on the full sequence of Eq.~\eqref{eq:worldbend:packing} for all $N$ steps ($k=N$).

Removing cross-time reprojection gives the largest drop on all six metrics.
EPE rises from $6.67$ to $16.38$, and RPE-R in camera retargeting rises from $0.47^\circ$ to $4.27^\circ$.
This variant learns to copy the visible target pixels, so it fails when the guidance is rendered from other times and views, as at inference.
Without two-stage inference, all metrics also degrade, but much less.
EPE rises to $7.84$ and R-LPIPS to $0.177$, and imaging quality drops from $0.672$ to $0.641$.
The adapters are trained mainly at high noise levels and only on monocular videos.
Leaving the late, low-noise steps to the pretrained model thus gives better appearance and more accurate motion.

\begin{table}[t]
\centering
\caption{\textbf{Ablations.}
Each variant changes one component of the full model.
Table~\ref{tab:experiments:training-ablation} shows a subset of the I2V results.
Image-to-video (I2V) motion control uses the metrics of Table~\ref{tab:experiments:i2v}.
Camera retargeting uses the large viewpoint change paths and the metrics of Table~\ref{tab:experiments:camretarget}.}
\label{tab:supp:moreAblation}
\footnotesize
\setlength{\tabcolsep}{2pt}
\begin{tabular*}{\linewidth}{@{\extracolsep{\fill}}lcccccc@{}}
\toprule
& \multicolumn{3}{c}{I2V motion control} & \multicolumn{3}{c}{Camera retargeting} \\
\cmidrule(lr){2-4}\cmidrule(l){5-7}
Variant & EPE$\downarrow$ & PCK@1\%$\uparrow$ & R-LPIPS$\downarrow$ & RPE-R$\downarrow$ & ATE$\downarrow$ & Img.$\uparrow$ \\
\midrule
Full model & \textbf{6.67} & \textbf{0.855} & \textbf{0.150} & \textbf{0.47} & \textbf{0.359} & \textbf{0.672} \\
\midrule
\multicolumn{7}{@{}l}{\emph{Representation}} \\
\quad w/o $\mathbf{F}^{\mathrm{xyz}}$ & 8.41 & 0.774 & 0.185 & 0.86 & 0.512 & 0.655 \\
\quad w/o $\mathbf{F}^{\mathrm{rgb}}$ & 8.97 & 0.758 & 0.178 & 0.71 & 0.468 & 0.631 \\
\addlinespace[2pt]
\multicolumn{7}{@{}l}{\emph{Training}} \\
\quad Shift $5.0$ & 7.08 & 0.831 & 0.156 & 0.58 & 0.402 & 0.664 \\
\quad Shift $2.22$ & 7.86 & 0.792 & 0.164 & 0.79 & 0.487 & 0.657 \\
\quad $c_{\mathrm{R}}=2.0$ & 6.94 & 0.841 & 0.165 & 0.53 & 0.381 & 0.649 \\
\quad w/o cross-time & 16.38 & 0.541 & 0.247 & 4.27 & 1.204 & 0.622 \\
\addlinespace[2pt]
\multicolumn{7}{@{}l}{\emph{Inference}} \\
\quad w/o two-stage & 7.84 & 0.772 & 0.177 & 0.56 & 0.412 & 0.641 \\
\bottomrule
\end{tabular*}
\end{table}

\subsection{Switch Ratio of Two-Stage Inference}
\label{supp:worldbend:switch}

\begin{figure}[t]
    \centering
    \includegraphics[width=\columnwidth]{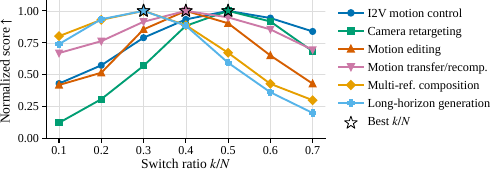}
    \caption{\textbf{Switch ratio.}
    Task score versus the switch ratio $k/N$ of two-stage inference.
    Scores are normalized separately for each task, with higher values indicating better performance.
    Stars mark the best ratio.}
    \label{fig:supp:switchRatio}
\end{figure}

Fig.~\ref{fig:supp:switchRatio} examines the switch ratio $k/N$ of two-stage inference (Sec.~\ref{sec:method:h3}).
A small $k/N$ switches to the pretrained model before layout and motion are set, which weakens adherence to the authored controls.
A large $k/N$ leaves fewer steps to the pretrained model, which can give stiff motion and appearance artifacts, since the adapters are trained only on monocular videos.
With $k=N$, even the motion accuracy drops (Table~\ref{tab:supp:moreAblation}).
Camera retargeting, motion editing, and motion transfer achieve their highest scores at $k/N=0.4$--$0.5$.
These tasks use real source videos and dense controls for accurate camera and object motion.
Multi-reference composition and long-horizon generation use sparser controls and peak at $k/N=0.3$, which leaves more appearance refinement to the pretrained model.

\subsection{Inference Time and Agent Cost}
\label{supp:worldbend:cost}

Table~\ref{tab:supp:inference-cost} reports the inference time and agent API cost.

\paragraph{Inference time.}
We time five multi-reference composition examples and compare them with one shared run of native MiniMax-H3 Ref2VA, which receives a 3D blockout video.
All runs use $640{\times}1120$ resolution, $124$ frames, $30$ denoising updates, and four GPUs.
At $k/N=0.3$, \method{} reduces the mean time per denoising step from $8.02$ to $3.95$ seconds, a $2.03\times$ speedup.
Its first stage uses low-resolution reference images and guidance videos, and its second stage conditions only on the reference images.
The baseline processes the blockout video at every step.

\begin{table}[t]
    \centering
    \caption{\textbf{Inference time and agent API cost.}
    Time is averaged over $30$ denoising updates and includes both stages for ours at $k/N=0.3$.
    Baselines: native MiniMax-H3 Ref2VA for time and its paired blockout authoring for API cost.}
    \label{tab:supp:inference-cost}
    \footnotesize
    \setlength{\tabcolsep}{2.5pt}
    \begin{tabular}{@{}lcccc@{}}
        \toprule
        & \multicolumn{2}{c}{Video inference} & \multicolumn{2}{c}{Agent authoring} \\
        \cmidrule(lr){2-3}\cmidrule(l){4-5}
        Method & s/step$\downarrow$ & Speedup$\uparrow$ & API cost (\$)$\downarrow$ & Ratio$\downarrow$ \\
        \midrule
        Baseline & $8.02$ & $1.00\times$ & $7.08$ & $1.00$ \\
        \method{} (Ours) & $3.95$ & $2.03\times$ & $5.42$ & $0.77$ \\
        \bottomrule
    \end{tabular}
\end{table}

\paragraph{Agent cost.}
We compare our workflow with 3D blockout authoring using the same agent, examples, and instructions.
We compute API costs with the standard API rates of GPT-6 Astra.
Our workflow reduces the API cost from \$7.08 to \$5.42, a $23.4\%$ reduction.
The agent loads reconstructed point clouds into Blender and controls a few motion handles, so it does not need to build a complete blockout or animate every part.
For example, a rigid handle can move a person's torso, and the model infers the limb motion.

\subsection{Reference Binding Accuracy}
\label{supp:worldbend:binding}

\begin{table}[t]
\centering
\caption{\textbf{Reference binding accuracy.}
R-PSNR and R-LPIPS between each generated frame and the reference appearance rendered at its authored position.
Foreground covers moving objects, and background covers the static scene.}
\label{tab:supp:binding}
\footnotesize
\setlength{\tabcolsep}{3pt}
\begin{tabular*}{\linewidth}{@{\extracolsep{\fill}}lcccc@{}}
\toprule
& \multicolumn{2}{c}{Foreground} & \multicolumn{2}{c}{Background} \\
\cmidrule(lr){2-3}\cmidrule(l){4-5}
Method & R-PSNR$\uparrow$ & R-LPIPS$\downarrow$ & R-PSNR$\uparrow$ & R-LPIPS$\downarrow$ \\
\midrule
\multicolumn{5}{@{}l}{\emph{Multi-reference composition}} \\
\quad Seedance~2.0~\cite{bytedance2026seedance2} & 11.86 & 0.507 & 13.42 & 0.451 \\
\quad MiniMax-H3~\cite{minimax2026h3} & 11.21 & 0.534 & 12.87 & 0.476 \\
\quad \method{} (Ours) & \textbf{17.83} & \textbf{0.291} & \textbf{19.58} & \textbf{0.243} \\
\addlinespace[2pt]
\multicolumn{5}{@{}l}{\emph{Camera retargeting}} \\
\quad Holo4D-14B~\cite{lan2026holo4d} & 16.42 & 0.338 & 18.71 & 0.274 \\
\quad Vista4D~\cite{lin2026vista4d} & 16.88 & 0.321 & 19.24 & 0.259 \\
\quad \method{} (Ours) & \textbf{18.07} & \textbf{0.276} & \textbf{20.94} & \textbf{0.211} \\
\bottomrule
\end{tabular*}
\end{table}

This subsection measures whether each generated region shows the appearance of the reference it is bound to.
The authored 4D scene defines where each reference should appear.
Its RGB guidance frame $\mathbf{F}^{\mathrm{rgb}}_t$ therefore shows the expected appearance at each observed pixel.
We split these pixels into a foreground mask on the handle centers of moving objects and a background mask on the static geometry.
Within each mask, we compute R-PSNR and R-LPIPS between the generated frame and $\mathbf{F}^{\mathrm{rgb}}_t$, after the temporal alignment of each task protocol.
A region that copies the blockout (Fig.~\ref{fig:teaser_attention}) or binds to the wrong reference (Fig.~\ref{fig:experiments:representationAblation}(a)) looks different and thus has a lower R-PSNR and a higher R-LPIPS.

All methods are evaluated with the same masks (Table~\ref{tab:supp:binding}).
For multi-reference composition, we compare with Seedance~2.0 and MiniMax-H3 on the 11 cases of Sec.~\ref{supp:worldbend:tasks:multiRef}.
For camera retargeting, we compare with Holo4D-14B and Vista4D on the 20 large viewpoint change paths of Sec.~\ref{supp:worldbend:tasks:camretarget}.

In multi-reference composition, \method{} raises the foreground R-PSNR from $11.86$ (Seedance~2.0) to $17.83$ and lowers R-LPIPS from $0.507$ to $0.291$.
The baselines link each blockout object to its reference only through the prompt, so a region can take the appearance of another reference.
In camera retargeting, the baselines also see the source video, so the gap is smaller.
\method{} still scores best, with a foreground R-PSNR of $18.07$ compared with $16.88$ for Vista4D.
Explicit correspondence thus helps most when several references must be placed in a new scene.

\section{Prompts for VLM-Based Evaluation}
\label{supp:worldbend:vlmPrompts}

This section lists the prompt templates for VLM-based scoring in Sec.~\ref{supp:worldbend:eval}.
They cover four tasks: video motion editing, motion transfer and recomposition, multi-reference composition, and long-horizon video generation.

\paragraph{Query structure.}
Each query uses the common instruction (Prompt~\ref{box:vlm:common}) to score one generated video.
We fill its placeholders with the rubrics for the selected dimensions (Prompt~\ref{box:vlm:rubrics}) and the task-specific block (Prompts~\ref{box:vlm:motionEdit}--\ref{box:vlm:longHorizon}).
Text placeholders, such as \ph{editing\_prompt}, are filled with values from the test case.
Media placeholders are replaced by the corresponding image or video attachments, identified by labels such as \promptlabel{Source video}.

\paragraph{Judge inputs.}
For each test case, the judge receives the same task text and source video or reference media for every method.
Each query also includes one generated video.

\paragraph{Responses and aggregation.}
The judge gives a one-sentence reason before each score and returns the results in a single JSON object.
A response is valid only if it parses as JSON and every score is an integer from $1$ to $5$.
We repeat queries that return invalid responses.
For each video, we collect five valid responses and average the five scores for each dimension.

\begin{promptbox}[label=box:vlm:common]{Common instruction}
You are an expert evaluator of AI-generated videos.
You will receive the inputs for one video generation task and one generated video.
The inputs describe the user's intended result.
Evaluate only the generated video, using the intended result and the specified scoring dimensions.

\smallskip
\ph{task\_block}

\smallskip
Score the generated video on these dimensions: \ph{dimension\_list}.
Use the corresponding rubric for each dimension.

\smallskip
\ph{dimension\_rubrics}

\smallskip
Rules:
\rubric{1.}{Watch the entire generated video before scoring it.}
\rubric{2.}{Score each dimension independently. For example, do not lower the visual quality score because the motion differs from the text.}
\rubric{3.}{Give each score as an integer from $1$ (worst) to $5$ (best).}

\smallskip
Return only one JSON object, with one entry per scored dimension:
\begin{verbatim}
{
  "<dimension>": {
    "reason": "<one sentence>",
    "score": <integer from 1 to 5>
  },
  ...
}
\end{verbatim}
Use the corresponding key for each scored dimension: \texttt{visual\_quality}, \texttt{text\_alignment}, \texttt{motion\_plausibility}, or \texttt{scene\_consistency}.
\end{promptbox}

\begin{promptbox}[label=box:vlm:rubrics]{Dimension rubrics}
\textbf{Visual quality.}
Judge the generated video on its own.
Consider sharpness, texture detail, temporal stability, and artifacts such as blur, flicker, warping, and distorted faces, hands, or bodies.
\rubric{5}{Sharp and temporally stable, with no visible artifacts.}
\rubric{4}{Minor artifacts visible only on close inspection.}
\rubric{3}{Clear artifacts in some frames or regions, but the content remains recognizable.}
\rubric{2}{Frequent or pronounced artifacts, such as melting objects or distorted bodies.}
\rubric{1}{Severe visual corruption in most frames.}

\medskip
\textbf{Text alignment.}
Compare the generated video with the task description and the reference media cited in the text.
Consider the subjects, their actions and action order, their placement, and the camera motion.
\rubric{5}{All instructions about subjects, actions, placement, and camera motion are followed.}
\rubric{4}{All main requirements are met, with minor deviations in secondary details.}
\rubric{3}{Some main requirements are met, but important instructions are missing or incorrect.}
\rubric{2}{Only a few requested elements are present.}
\rubric{1}{The video is unrelated to the text.}

\medskip
\textbf{Motion plausibility.}
Judge whether the motion of people, animals, objects, and the camera is natural and physically coherent.
Unusual actions, such as somersaults, can be plausible when performed coherently.
\rubric{5}{Natural motion throughout, with stable contacts and smooth changes in speed.}
\rubric{4}{Mostly natural motion, with brief, minor issues such as slight foot sliding.}
\rubric{3}{Noticeable issues in some segments, such as sliding, floating, jitter, or abrupt changes/minor distortion in limbs.}
\rubric{2}{Frequent implausible motion, such as impossible joint bending, objects passing through each other, or distortion.}
\rubric{1}{Chaotic or physically impossible motion in most of the video.}

\medskip
\textbf{Scene consistency.}
Judge whether the scene layout, background, and subject appearance remain consistent throughout the video.
When reference images or videos are provided, subject appearance and the background should also match the references.
\rubric{5}{Consistent throughout. Regions that leave and re-enter the view retain their appearance.}
\rubric{4}{Minor changes in fine details only.}
\rubric{3}{Noticeable changes in color or background elements, but the subjects remain recognizable.}
\rubric{2}{Major inconsistencies, such as subjects appearing, disappearing, or swapping identities, or backgrounds changing when revisited.}
\rubric{1}{The scene or the main subjects change completely.}
\end{promptbox}

\begin{promptbox}[label=box:vlm:motionEdit]{Video motion editing}
Task: video motion editing.
The task is to change the motion of one or more objects in a source video.
The editing prompt specifies the new motion and may also specify a new camera path.

\smallskip
\promptlabel{Source video} \ph{source\_video}\\
\promptlabel{Editing prompt} \ph{editing\_prompt}\\
\promptlabel{Generated video} \ph{generated\_video}

\smallskip
For text alignment, check that the edited objects follow the requested motion.
If a camera path is specified, check that the camera follows it.
The subjects and scene of the source video should otherwise remain unchanged.
Assign a lower text-alignment score if the video repeats the source motion instead of performing the requested edit.
\end{promptbox}

\begin{promptbox}[label=box:vlm:recomposition]{Motion transfer and recomposition}
Task: motion transfer and recomposition.
The task is to compose a new shot from reference media.
Reference images provide characters, objects, or poses.
Reference videos provide motion patterns.
The shot script identifies them as \texttt{<Picture $k$>} and \texttt{<Video $k$>}.

\smallskip
\promptlabel{Reference images} \texttt{<Picture 1>} \ph{ref\_image\_1}, \ldots, \texttt{<Picture $M$>} \ph{ref\_image\_M}\\
\promptlabel{Reference videos} \texttt{<Video 1>} \ph{ref\_video\_1}, \ldots, \texttt{<Video $K$>} \ph{ref\_video\_K}\\
\promptlabel{Shot script} \ph{shot\_script}\\
\promptlabel{Generated video} \ph{generated\_video}

\smallskip
For text alignment, check that each referenced character or object matches the appearance of its reference image.
The motion should follow the pattern and rhythm of the reference video.
Any specified pose should match its reference image.
Also check the placement, action order, and camera path specified in the shot script.
\end{promptbox}

\begin{promptbox}[label=box:vlm:multiRef]{Multi-reference composition}
Task: multi-reference composition.
The task is to compose characters, objects, and a background from several reference images into a new scene.
The shot script specifies object placement, object motion, and the camera path.
It identifies the reference images as \texttt{<Picture $k$>}.

\smallskip
\promptlabel{Reference images} \texttt{<Picture 1>} \ph{ref\_image\_1}, \ldots, \texttt{<Picture $M$>} \ph{ref\_image\_M}\\
\promptlabel{Shot script} \ph{shot\_script}\\
\promptlabel{Generated video} \ph{generated\_video}

\smallskip
For text alignment, check that object placement, object motion, and the camera path follow the shot script.
For scene consistency, check that each subject retains the appearance of its own reference image.
The background should also match its reference.
Penalize identity swaps, merged or duplicated subjects, and subjects that disappear.
\end{promptbox}

\begin{promptbox}[label=box:vlm:longHorizon]{Long-horizon video generation}
Task: long-horizon video generation.
The generated video lasts \ph{duration} seconds.
It depicts one world in which several participants perform timed actions.
The prompt describes the world and the participants and specifies the action times.

\smallskip
\promptlabel{Prompt} \ph{benchmark\_prompt}\\
\promptlabel{Generated video} \ph{generated\_video}

\smallskip
For text alignment, check whether each action occurs near its specified time.
For scene consistency, assess the entire video.
Places and participants should retain their appearance after leaving and re-entering the view.
Also check that the video remains coherent and smooth throughout.
\end{promptbox}

\section{Societal Impact}
\label{supp:worldbend:impact}

\method{} makes it easier to compose realistic videos that place people and objects from real images and videos into new scenes and motions.
This can help filmmaking, previsualization, and education, but it can also be misused to create misleading videos of real people, such as fake events or impersonations.
The method inherits the safeguards and biases of the pretrained video generator, and our training videos come from the public SpatialVID-HQ~\cite{wang2025spatialvid} and OpenVid-1M~\cite{nan2025openvid} datasets, which may contain people who did not explicitly consent to this use.

\end{document}